\documentclass[10pt]{article}
\usepackage[preprint]{tmlr}
\usepackage{amsmath,amssymb,booktabs,array,tabularx,multirow}
\input{table_number_formatting}
\usepackage{graphicx}
\usepackage{xcolor}
\usepackage{placeins}
\usepackage[figuresright]{rotating}
\usepackage{hyperref}
\usepackage{url}
\hypersetup{colorlinks=true,linkcolor=blue,citecolor=blue,urlcolor=blue}
\hypersetup{
  pdftitle={IRMA: Irregular Multivariate Time Series Forecasting and Classification with Transformers},
  pdfsubject={Irregular multivariate time-series forecasting and classification},
  pdfkeywords={irregular time series, forecasting, classification, Transformer, IRMA}
}
\newcommand{\model}{\textsc{IRMA}}

\newcommand{\concat}{\mathbin\Vert}

\title{IRMA: Irregular Multivariate Time Series Forecasting and Classification with Transformers}
\author{\name Clément Targe\textsuperscript{1} \email clement.targe@unige.ch \\[0.5em]
        \name Sophie de Seigneux\textsuperscript{1,2} \email sophie.deseigneux@hug.ch \\[0.5em]
        \name Christian Lovis\textsuperscript{1,2} \email christian.lovis@hug.ch \\[0.5em]
        \name François Fleuret\textsuperscript{1,3} \email francois.fleuret@unige.ch \\[0.8em]
        \addr \textsuperscript{1}University of Geneva, Switzerland \\
        \addr \textsuperscript{2}Geneva University Hospitals, Switzerland \\
        \addr \textsuperscript{3}Meta FAIR}
\hypersetup{pdfauthor={Clément Targe, Sophie de Seigneux, Christian Lovis, François Fleuret}}

\begin{document}
\maketitle
\begin{abstract}

Irregular multivariate time series contain unevenly sampled channels and are often handled through imputation or specialized architectures. We ask whether a standard decoder-only Transformer, without irregularity-specific architectural modules, can instead handle irregularity through its input sequence. We introduce \model{} (Irregular Records Modeled with Attention), which handles forecasting and classification directly from observations.
\model{} processes observation tokens encoding times, values, and channels, with forecast request tokens in the same sequence specifying target channels and future times. Both tasks jointly reconstruct masked observation values through self-supervised learning (SSL).
Compared with 23 forecasting baselines, \model{} achieves mean squared error (MSE) 0.9\% lower and mean absolute error (MAE) 7.0\% lower than the strongest respective baselines, using means across four datasets spanning healthcare, climate, and human activity, while training $1.9\times$ and $3.0\times$ faster, respectively. Across three clinical classification tasks and 16 baselines, mean area under the receiver operating characteristic curve (AUROC) and mean normalized area under the precision--recall curve (nAUPRC) are 0.2 and 0.7 percentage points below the strongest baseline, respectively, with $3.4\times$ faster training. Code available at \url{https://github.com/clemtarge/irma}.

\end{abstract}

\section{Introduction}
\label{sec:introduction}
Measurements in clinical records, environmental stations, and wearable sensors arrive at channel-dependent times. Mapping these observations to a regular grid requires decisions about how to fill unobserved entries, while the sampling pattern itself may be informative~\citep{cheRecurrentNeuralNetworks2018}. Continuous-time models, graphs, and patches offer ways to capture temporal and cross-channel structure, but tie irregular-data handling to specialized architectures~\citep{rubanovaLatentOrdinaryDifferential2019,yalavarthi2024grafiti,zhangIrregularMultivariateTime2024}.

Several methods process irregular measurements without first placing them on a regular grid. The Self-supervised Transformer for Time-Series (STraTS; \citealp{tipirneniSelfSupervisedTransformerSparse2022}) embeds each observation as a triplet of measurement time, channel, and value. It pretrains on forecasting before fine-tuning for clinical classification. Query-based irregular time series embedding (QuITE; \citealp{lim2026quite}) uses learned queries to summarize observations into inputs for an existing forecasting or classification backbone. \model{} keeps individual observation tokens within the backbone, adds request tokens to the same input sequence to specify forecast targets, and trains masked-value reconstruction jointly with each prediction task.

\model{} represents each observation as one token encoding its time, value, and channel, without requiring imputation. For forecasting, request tokens specify a channel, when the forecast is made, and how far ahead to predict. For classification, the model predicts a record label from observations within the input window. Reconstructing randomly masked observation values provides a self-supervised learning (SSL) objective trained jointly with forecasting or classification, following auxiliary reconstruction in time series~\citep{chowdhury2022tarnet} and image classification~\citep{zhang2016augmenting}. Both tasks use the same backbone design, with separate models trained from scratch for each dataset and task.

Our contribution is the design and evaluation of a specific combination for irregular forecasting and classification: a single observation--request sequence, a decoder-only backbone following the generative pretrained Transformer (GPT) design~\citep{radford2018generative}, a quantized value vocabulary for forecasting, and joint SSL. The Transformer architecture and token factorization follow established approaches.

Four forecasting datasets and three clinical classification tasks assess accuracy, model size, and computational cost. \model{} achieves the lowest mean MSE and MAE against 23 forecasting baselines, and ranks third in mean AUROC and second in normalized AUPRC against 16 classification baselines. It trains $1.9\times$ faster than the strongest MSE baseline and $3.4\times$ faster than the strongest classification baseline. We also evaluate \model{} (small), a two-layer variant with approximately 42k parameters that remains competitive on both tasks (Section~\ref{sec:results-size}). Ten-model ensembles examine \model{}'s accuracy--compute trade-off on both tasks. An additional study in Appendix~\ref{app:static} investigates how to incorporate static patient features such as age or gender.

\section{Related work}
\label{sec:related}
\paragraph{Observation-level models.}
Gated recurrent units with trainable decays (GRU-D; \citealp{cheRecurrentNeuralNetworks2018}) incorporate missingness and elapsed time recurrently. Continuous-time alternatives include latent ordinary differential equations (ODEs; \citealp{rubanovaLatentOrdinaryDifferential2019}), continuous recurrent units (CRU; \citealp{schirmer2022cru}), and Neural Flows~\citep{bilos2021neuralflows}. STraTS~\citep{tipirneniSelfSupervisedTransformerSparse2022} outputs one forecast per channel for a fixed two-hour future window, without taking requested target timestamps as inputs. \model{} specifies a chosen channel and precise forecast time in each request token, allowing multiple times per channel to be queried in one forward pass. Set functions for time series (SeFT; \citealp{horn2020set}) treat a record as an unordered collection of time--channel--value observations: reordering the input leaves the prediction unchanged, while timestamps preserve temporal information. MultivariateGPT~\citep{loza2025multivariategpt} uses a decoder-only Transformer to generate future measurement types, time gaps, and values sequentially, with Gaussian distributions for numerical outputs. It can also use supplied future timestamps, but fills the unknown values autoregressively. In our forecasting setup, \model{} answers all channel--time requests directly from the observed history in one forward pass, predicting value-bin distributions without feeding predictions into subsequent requests.

\paragraph{Irregular dependencies and queries.}
Graph neural networks (GNNs; \citealp{gori2005graph,scarselli2009graph}) model dependencies between observations or channels. Transformable Patching Graph Neural Networks (tPatchGNN; \citealp{zhangIrregularMultivariateTime2024}) connect temporally aligned patches through learned graphs, while Hi-Patch~\citep{luo2025hipatch} aggregates observation graphs into progressively larger patches. GraFITi~\citep{yalavarthi2024grafiti} predicts values on edges connecting time and channel nodes, and Raindrop~\citep{zhang2022raindrop} learns a sensor graph for each record. HyperIMTS~\citep{li2025hyperimts} and adaptive spatio-temporal graph interactions (ASTGI; \citealp{liu2026astgi}) predict queried observations through hypergraphs and adaptive graphs, respectively. Other approaches organize observations across temporal scales: Warpformer~\citep{zhang2023warpformer} learns time warping and attention at multiple resolutions, whereas ReIMTS~\citep{li2026reimts} recursively divides the input window while preserving timestamps. Multi-time attention networks (mTAN; \citealp{shuklaMultiTimeAttentionNetworks2021}) use learned time embeddings and attention to aggregate observations into a fixed-length sequence. TFMixer~\citep{qiu2026tfmixer} combines local patch attention with global frequency features computed from irregular timestamps.

Query-based models differ in how they use observations and forecast targets. LakeFM~\citep{neog2026lakefm} passes measurement tokens through separate encoder and decoder modules pretrained across systems. QuITE~\citep{lim2026quite} summarizes observations with learned queries before passing them to a forecasting or classification backbone, without imputing missing values. Its hierarchical extension, QuITE++~\citep{lim2026quite}, combines patch- and channel-level attention with a decoder queried at future timestamps. WrapFlow~\citep{shen2026wrapflow} processes observation events and gap tokens with a Transformer, then forecasts through residual flow matching. \model{} processes observations and forecast requests together in one decoder-only sequence, retaining individual observation tokens throughout the backbone and predicting distributions over value bins.

\paragraph{Regular-input models and imputation.}
PatchTST~\citep{nieTimeSeriesWorth2022} groups consecutive values into temporal patch tokens and processes each channel independently with shared Transformer weights. iTransformer~\citep{liu2024itransformer} instead uses one token per channel's input history and attends across channels. In our benchmark, their imputation-based variants receive gridded histories, while their QuITE variants aggregate irregular observations directly. Last observation carried forward (LOCF) repeats a channel's latest observed value; self-attention-based imputation for time series (SAITS; \citealp{duSAITSSelfAttentionbasedImputation2023}) learns to fill missing values using temporal and cross-channel dependencies.

\paragraph{Transformer components.}
Fourier features~\citep{tancikFourierFeaturesLet2020} were studied for fitting continuous coordinate functions with multilayer perceptrons; here they encode times, horizons, and values within tokens. Rotary position embedding (RoPE; \citealp{suRoFormerEnhancedTransformer2024}) and learnable RoPE frequencies (LeRoPE; \citealp{karypis2026lerope}) encode token positions in language models. MIRA~\citep{li2025mira} applies RoPE directly to clinical timestamps, combining fixed frequencies with mixture-of-experts layers and neural ODE forecasting. We use the same timestamp-based rotations to encode elapsed time and learn their frequencies with LeRoPE. Chronos~\citep{ansari2024chronos} quantizes both inputs and targets for autoregressive univariate forecasting. \model{} keeps observed values continuous at input and predicts quantized targets at requested times and channels.

\paragraph{Joint self-supervision.}
Bidirectional Encoder Representations from Transformers (BERT; \citealp{devlinBERTPretrainingDeep2019}) pretrains by reconstructing masked tokens, while STraTS~\citep{tipirneniSelfSupervisedTransformerSparse2022} pretrains by forecasting; both then fine-tune for supervised tasks. \model{} trains reconstruction jointly with forecasting or classification, without a separate pretraining stage. Task-Aware Reconstruction Network (TARNet; \citealp{chowdhury2022tarnet}) also couples reconstruction with supervised learning, using attention-guided masking and alternating updates.

\paragraph{Paper organization.}
First, Section~\ref{sec:method} describes the method for both forecasting and classification tasks. Second, Sections~\ref{sec:experiments} and~\ref{sec:results} present the evaluation protocol, main results, and ablations. Finally, Section~\ref{sec:discussion} explains how request tokens enable flexible forecasting and discusses the method's limitations, before we conclude. The appendices provide data and configuration details, static-feature ablations, computational costs, and the effect of ensemble size.

\begin{table}[!b]
\caption{Task-specific choices in \model{}. Both tasks share input encodings, timestamp rotations, Transformer blocks, and masked-value reconstruction. $N_o$ and $N_r$ count observation and request tokens; $D$ is the token width.}
\label{tab:task-comparison}
\begin{center}
\begin{tabularx}{\linewidth}{@{}l>{\raggedright\arraybackslash}X>{\raggedright\arraybackslash}X@{}}
\toprule
Component & Forecasting & Classification \\
\midrule
Observation token fields & Time, no-horizon vector, value, channel & Time, value, channel \\
Request token fields & Forecast origin, horizon, no-value vector, channel & No requests \\
Sequence length & $N_o+N_r$ & $N_o$ \\
Field width & $D/4$ & $\approx D/3$ \\
Attention & Causal; requests don't attend to each other & Full attention \\
Prediction head & Linear projection + softmax $\to$ vocabulary distribution; expectation gives the forecast & Channel-wise max pooling ($C\times D$) $\to$ flatten $\to$ linear projection + sigmoid $\to$ probability \\
Task loss & Cross-entropy over requests & Binary cross-entropy \\
\bottomrule
\end{tabularx}
\end{center}
\end{table}

\section{Method}
\label{sec:method}
An irregular multivariate record contains observations $(t_i,v_i,c_i)$: measurement time, value, and the channel of observation $i$, with $c_i\in\{1,\ldots,C\}$. Each observation becomes one token of width $D$. The architecture accepts different channel counts, with a channel table instantiated per dataset. Table~\ref{tab:task-comparison} summarizes the task-specific choices. Static covariates are excluded from the main comparisons and studied in Appendix~\ref{app:static}.
\begin{figure}[t]
    \centering
    \includegraphics[width=\linewidth]{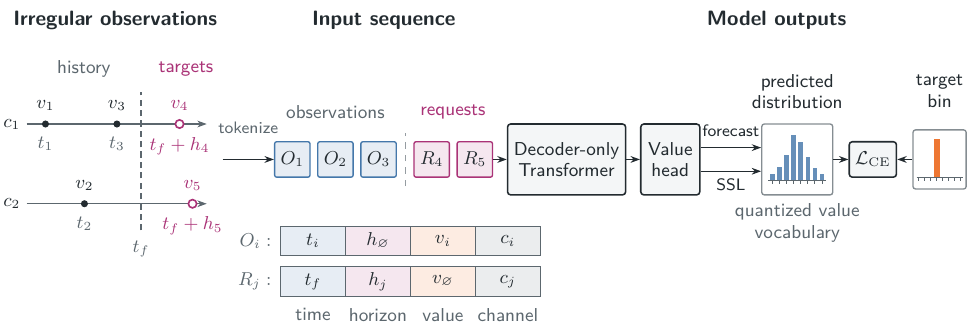}
    \caption{\model{} forecasting overview. Three observations from channels $c_1,c_2$ become tokens $O_1,O_2,O_3$, with fields for time, no-horizon, value, and channel. Observations use the learned no-horizon vector $h_{\varnothing}$. At forecast origin $t_f$, request tokens $R_4,R_5$ ask for values at $t_f+h_4$ and $t_f+h_5$, filling their unknown value fields with $v_{\varnothing}$. The attention mask is causal and prevents requests from attending to one another (Figure~\ref{fig:forecasting-mask}). The decoder-only Transformer and value head predict distributions over a quantized value vocabulary. Cross-entropy (CE) supervises forecast requests and reconstruction of randomly masked observation values for self-supervised learning (SSL).}
    \label{fig:forecasting}
\end{figure}

\subsection{Input tokens and embeddings}
\label{sec:method-inputs}
\paragraph{Scalar encoding and value vocabulary.}
We standardize each value as $z=(v-\mu_c)/\sigma_c$, using the channel mean $\mu_c$ and standard deviation $\sigma_c$, then clip $z$ to $[-5,5]$, approximately $\pm5$ standard deviations. Dividing this interval into $B$ uniform bins gives the \emph{value vocabulary}, with target bin $q_i$.

Fixed Fourier features~\citep{tancikFourierFeaturesLet2020} encode normalized continuous times, horizons, and values as sine--cosine pairs. For a normalized scalar $u$,
\begin{equation}
\phi(u)=\bigl(\cos(2\pi f_r u),\ \sin(2\pi f_r u)\bigr)_r
\label{eq:fourier}
\end{equation}
As in the positional encoding used by neural radiance fields (NeRF; \citealp{mildenhall2020nerf}), we use fixed sine--cosine features with frequencies $f_r$ logarithmically spaced over a fixed range. Channels and categorical values use learned embeddings. Encoded fields are concatenated into each token. Appendix~\ref{app:implementation} gives scalar normalization and frequency details.

\paragraph{Forecast requests.}
The forecast origin $t_f$ is when a prediction is requested, using observations with $t_i<t_f$. A request $(h_j,c_j)$ asks for channel $c_j$ at $t_f+h_j$, e.g. at $t_f=2$\,p.m., a six-hour horizon $h_j=6$ asks for the $c_j$ value at 8\,p.m. Observation and request tokens ($O_i$ and $R_j$ respectively) contain four fields:
\begin{equation}
O_i=(t_i,h_{\varnothing},v_i,c_i),
\qquad
R_j=(t_f,h_j,v_{\varnothing},c_j)
\label{eq:forecast-tokens}
\end{equation}
The learned vectors $h_{\varnothing}$ and $v_{\varnothing}$ fill the absent horizon and unknown value fields, respectively. Requests follow observations in the same sequence, as illustrated in Figure~\ref{fig:forecasting}. Section~\ref{sec:discussion} explains how varying the content and position of request tokens in the sequence enables flexible forecasting: querying different channels and horizons, updating predictions as new observations arrive, or performing autoregressive rollouts.

\subsection{Transformer and attention}
\label{sec:method-attention}
Both tasks share a pre-normalized decoder-only Transformer with multi-head self-attention~\citep{vaswaniAttentionAllYou2017}. Rotary position embedding (RoPE; \citealp{suRoFormerEnhancedTransformer2024}) rotates attention queries and keys using observation times $t_i$ or forecast origins $t_f$ for requests. Relative rotations encode elapsed time; horizons remain separate input fields. Learnable RoPE frequencies (LeRoPE; \citealp{karypis2026lerope}) adapt the rotation frequencies during training. Appendix~\ref{app:implementation} gives the block and frequency parameterization.

Observation tokens are ordered by timestamp. The forecasting attention rules in Table~\ref{tab:task-comparison} make each request's prediction independent of other requests. Figure~\ref{fig:forecasting-mask} in Appendix~\ref{app:implementation} illustrates the mask.

\subsection{Prediction and training}
\label{sec:method-prediction}
\begin{figure}[t]
    \centering
    \includegraphics[width=\linewidth]{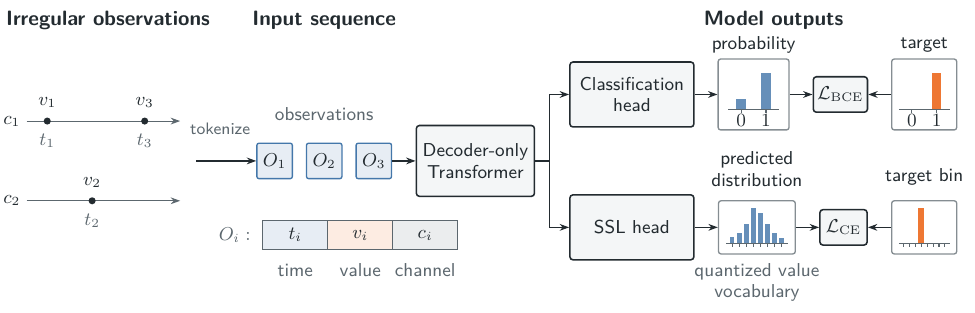}
    \caption{\model{} classification overview. Three observations from channels $c_1,c_2$ become tokens $O_1,O_2,O_3$, with fields for time, value, and channel. The decoder-only Transformer uses full attention. The classification head predicts a binary probability, trained with binary cross-entropy (BCE). As in forecasting (Figure~\ref{fig:forecasting}), the self-supervised learning (SSL) head predicts a distribution over the quantized value vocabulary and is trained with cross-entropy (CE) against target bins. Both heads share one forward pass; inference uses only the classification head.}
    \label{fig:classification}
\end{figure}

\paragraph{Prediction heads.}
For value prediction, a linear output head and softmax map a token's final state to a vocabulary distribution $p_i$. Each forecast request produces a value by taking the expectation over bin centers $b_k$ and restoring the channel scale:
\begin{equation}
\widehat v_j=\mu_{c_j}+\sigma_{c_j}\sum_{k=1}^{B}p_j(k)b_k
\label{eq:decode}
\end{equation}
For classification, the prediction head in Table~\ref{tab:task-comparison} produces the record probability $\widehat y$. A separate reconstruction head uses the same vocabulary projection and softmax as forecasting. Figure~\ref{fig:classification} shows both outputs.

\paragraph{Joint masked-value supervision.}
In both tasks, training replaces a random fraction $m$ of observation values with $v_{\varnothing}$~\citep{devlinBERTPretrainingDeep2019}. Masking acts as input data augmentation; $\lambda$ separately controls reconstruction supervision, applied only to masked observations. Task prediction and self-supervised reconstruction share one forward pass. The total loss is:
\begin{equation}
\mathcal L=\mathcal L_{\rm task}+\lambda\,\mathcal L_{\rm SSL}
\label{eq:joint-loss}
\end{equation}
We write the losses for one sample, with request tokens $\mathcal R$ and masked observations $\mathcal M$. In both losses below, $\ell_i=\operatorname{CE}(p_i,q_i)=-\log (p_i(q_i))$ is the cross-entropy (CE) for predicted probability distribution $p_i$ and target bin $q_i$.

For both tasks, channel weights $w_c$ are fixed inverse training-frequency weights to prevent more frequent channels from dominating value-prediction losses (Appendix~\ref{app:implementation}). The forecasting loss is
\begin{equation}
\mathcal L_{\rm forecast}
=\underbrace{\frac{1}{|\mathcal R|}\sum_{i\in\mathcal R}w_{c_i}\ell_i}_{\text{forecast requests}}
+\lambda\,\underbrace{\frac{1}{|\mathcal M|}\sum_{i\in\mathcal M}w_{c_i}\ell_i}_{\text{reconstruction}}
\label{eq:forecasting-loss}
\end{equation}
For classification, binary cross-entropy (BCE) supervises the record label $y\in\{0,1\}$ and predicted probability $\widehat y$, while reconstruction uses channel-weighted CE (as in forecasting):
\begin{equation}
\mathcal L_{\rm cls}
=\underbrace{\ell_{\rm BCE}(y,\widehat y)}_{\text{classification}}
+\lambda\,\underbrace{\frac{1}{|\mathcal M|}\sum_{i\in\mathcal M}w_{c_i}\ell_i}_{\text{reconstruction}}
\label{eq:classification-loss}
\end{equation}
where $\ell_{\rm BCE}(y,\widehat y)=-y\log\widehat y-(1-y)\log(1-\widehat y)$.

At inference, observation masking is disabled and classification uses only the record head.

\section{Experiments}
\label{sec:experiments}
Table~\ref{tab:dataset-summary} summarizes the task windows, dynamic channel counts, and training-input statistics for both tasks.
\begin{table}[!hb]
\caption{Dataset and task characteristics. Channel counts exclude static features. Obs./ch. is the mean number of observed input values per channel. Each training example defines a grid with one row per channel and one column per timestamp observed in any channel. Sparsity is the percentage of missing cells across all these grids.}
\label{tab:dataset-summary}
\begin{center}
\begin{tabularx}{\linewidth}{@{}>{\raggedright\arraybackslash}Xccccc@{}}
\toprule
Dataset / target & \shortstack{Input window} & \shortstack{Output window / target} & Channels & Obs./ch. & Sparsity \\
\midrule
\multicolumn{6}{@{}l}{\emph{Forecasting}} \\
MIMIC-III & 24 hours & 24 hours & 96 & 0.8 & 95.8\% \\
PhysioNet 2012 (P12) & 24 hours & 24 hours & 37 & 6.5 & 84.8\% \\
USHCN & 24 months & 1 month & 5 & 34.9 & 78.0\% \\
Human Activity & 3 seconds & 1 second & 12 & 22.7 & 75.0\% \\
\midrule
\multicolumn{6}{@{}l}{\emph{Classification}} \\
MIMIC-III mortality & 48 hours & $\{0,1\}$ & 96 & 1.5 & 96.7\% \\
P12 mortality & 48 hours & $\{0,1\}$ & 37 & 11.8 & 84.3\% \\
P12 length of stay $>3$ days & 48 hours & $\{0,1\}$ & 37 & 11.8 & 84.3\% \\
\bottomrule
\end{tabularx}
\end{center}
\end{table}

\subsection{Datasets and protocol}
\label{sec:experiments-data}
For forecasting, we follow the \emph{tPatchGNN protocol}~\citep{zhangIrregularMultivariateTime2024} on the Medical Information Mart for Intensive Care III (MIMIC-III; \citealp{johnsonMIMICIIIFreelyAccessible2016}), PhysioNet Challenge 2012 (P12; \citealp{silvaPredictingInHospitalMortality2012}), the United States Historical Climatology Network (USHCN; \citealp{menne2015long}), and Human Activity~\citep{localization_data_for_person_activity_196}. These cover clinical measurements, station-level climate, and wearable-sensor coordinates. Specifically, we retain its record-level split proportions, input and forecast windows (Table~\ref{tab:dataset-summary}), and evaluation on observed targets only.

For classification, we use the first 48 hours of measurements for three established tasks: MIMIC-III in-hospital mortality, P12 in-hospital mortality, and P12 hospital length of stay greater than three days, measured from ICU admission. The same 48-hour setting is used by SeFT~\citep{horn2020set} and mTAN~\citep{shuklaMultiTimeAttentionNetworks2021} for mortality, Raindrop~\citep{zhang2022raindrop} for P12 length of stay, and Hi-Patch~\citep{luo2025hipatch} for all three tasks.

Both tasks use a 60/20/20 training/validation/test split by source record, with classification retaining the clinical forecasting splits and channel sets. Static covariates are excluded from the main comparison (see Appendix~\ref{app:static} for their inclusion). Forecasting predicts every measured target in the prescribed future interval. Within each task, all methods share the same source observations, targets, and split assignments. Appendix~\ref{app:data} gives sample counts and preprocessing details.

\raggedbottom
\subsection{Models and baseline implementations}
\label{sec:experiments-models}
Each dataset/task has its own model, selected through two hyperparameter-optimization phases using maximal-update parameterization ($\mu$P; \citealp{yangTuningLargeNeural2021}). First, we tune optimization and supervision on a compact base model, \model{} (small). Second, we transfer these settings using $\mu$P while searching model scale to obtain \model{}. Appendix~\ref{app:selection} gives the search spaces and selected architectures; Section~\ref{sec:results-size} compares the two sizes reported in the main tables.

We use baseline implementations from the \href{https://github.com/Ladbaby/PyOmniTS}{PyOmniTS GitHub repository}, except for QuITE-based methods, which were unavailable in PyOmniTS and use the \href{https://github.com/Meaningfull9502/QuITE}{official QuITE repository}. The comparison includes 23 forecasting pipelines and their 16 classification-compatible variants, listed in Tables~\ref{tab:forecasting-results} and~\ref{tab:classification-results}. These cover the irregular graph, patch, recurrent, continuous-time, set, and attention models introduced in Section~\ref{sec:related}. PatchTST~\citep{nieTimeSeriesWorth2022} and iTransformer~\citep{liu2024itransformer} each use LOCF, SAITS~\citep{duSAITSSelfAttentionbasedImputation2023}, or QuITE~\citep{lim2026quite}. Imputation transforms only the input observations, and learned imputers fit training inputs only; QuITE requires no imputation.

For forecasting, we retain all measured targets within a fixed-duration horizon (e.g., 24 hours). Baseline target arrays are padded for minibatching, with masks excluding padding and unobserved entries from losses and metrics. Native irregular heads receive target timestamps; fixed-output heads are resized to the padded target length. These output-protocol adaptations modify only the output layer, leaving the rest of the architecture unchanged. Classification heads predict a binary label from the 48-hour input. Appendix~\ref{app:baselines} details these adaptations.

\subsection{Metrics and reporting}
\label{sec:experiments-metrics}
Forecasting uses MSE and MAE over observed targets. Classification uses AUROC and AUPRC. Overall scores are means across the three tasks, using normalized AUPRC (nAUPRC) to account for different class balances. Classification score differences are reported in absolute percentage points (pp). Appendices~\ref{app:metrics} and~\ref{app:means} define the scoring conventions and what ``mean'' denotes throughout the paper.

Individual models and ablations use five seeds; we report means and sample standard deviations (stds). Ten-model ensembles average independently trained models of each size, denoted 10-\model{} (small) and 10-\model{}, with five independent groups per variant~\citep{lakshminarayanan2017ensembles}. They assess \model{}'s accuracy--compute trade-off; baselines remain single-model comparisons, not matched-budget ensembles. Appendix~\ref{app:ensemble-size} extends the study to 100 models.

For both tasks, we report parameter counts, total training time, and time per epoch (Appendix~\ref{app:resources}), plus warmed prediction latency at batch sizes 1, 16, and 64 (protocol in Appendix~\ref{app:inference}). Training and timing runs for \model{} and baselines use one NVIDIA RTX 4090 with 24\,GB memory.

\section{Results}
\label{sec:results}
\subsection{Main results}
\label{sec:results-main}
\subsubsection{Forecasting}
\label{sec:results-forecasting}
In Table~\ref{tab:forecasting-results}, \model{} achieves lower mean MSE and MAE than all baselines. Its MSE is 0.94\% below HyperIMTS and its MAE is 6.97\% below ReIMTS, the strongest respective baselines. It trains $1.9\times$ and $3.0\times$ faster, respectively, by mean total training time (Table~\ref{tab:forecasting-training}). Its mean MSE is also 2.24\% below QuITE++, the second-best baseline on MSE, while training $26.5\times$ faster.

\model{} is particularly competitive on P12 and USHCN, whereas its largest gap to the strongest baselines occurs on MIMIC-III, which has the most channels and highest grid sparsity (Table~\ref{tab:dataset-summary}). Channel count, sparsity, and application domain vary together here, so their individual effects cannot be isolated.
\begin{table}[!htb]
\centering
\caption{Forecasting test errors (lower is better): mean $\pm$ std over 5 runs. 10-\model{} (small) and 10-\model{} average predictions from 10 independently trained models; five independent ensemble groups are evaluated for each. Multiply both means and stds by their header scale. Overall errors are geometric means across the four datasets to account for their different orders of magnitude. \textbf{Bold}/\underline{underline} mark the best/second-best values across all displayed rows. \model{} achieves 0.9\% lower mean MSE and 7.0\% lower mean MAE than the best respective baselines. The ensemble rows assess \model{}'s accuracy--compute trade-off; baselines are single models. Training costs and parameter counts appear in Table~\ref{tab:forecasting-training}; inference latency in Table~\ref{tab:forecasting-inference}.}
\label{tab:forecasting-results}
\par\vspace{\baselineskip}
\footnotesize
\resizebox{\linewidth}{!}{%
\setlength{\tabcolsep}{2pt}
\begin{tabular}{@{}lrrrrrrrrrr@{}}
\toprule
 & \multicolumn{2}{c}{MIMIC-III} & \multicolumn{2}{c}{P12} & \multicolumn{2}{c}{USHCN} & \multicolumn{2}{c}{Activity} & \multicolumn{2}{c}{\shortstack{Geometric\\mean}} \\
\cmidrule(lr){2-3}\cmidrule(lr){4-5}\cmidrule(lr){6-7}\cmidrule(lr){8-9}\cmidrule(lr){10-11}
Method & \multicolumn{1}{c}{\shortstack{MSE\\$10^{-2}$}} & \multicolumn{1}{c}{\shortstack{MAE\\$10^{-2}$}} & \multicolumn{1}{c}{\shortstack{MSE\\$10^{-3}$}} & \multicolumn{1}{c}{\shortstack{MAE\\$10^{-2}$}} & \multicolumn{1}{c}{\shortstack{MSE\\$10^{-1}$}} & \multicolumn{1}{c}{\shortstack{MAE\\$10^{-1}$}} & \multicolumn{1}{c}{\shortstack{MSE\\$10^{-3}$}} & \multicolumn{1}{c}{\shortstack{MAE\\$10^{-2}$}} & \multicolumn{1}{c}{\shortstack{MSE\\$10^{-2}$}} & \multicolumn{1}{c}{\shortstack{MAE\\$10^{-2}$}} \\
\midrule
\addlinespace[2pt]
\multicolumn{11}{@{}l}{\emph{Regular-input Transformers}} \\
\bottomrule
\end{tabular}
}
\end{table}

\paragraph{Inference.}
At batch size 64, \model{} is $6.1\times$ faster than ReIMTS but has $1.4\times$ the latency of HyperIMTS, by mean latency across datasets (Table~\ref{tab:forecasting-inference}). See Appendices~\ref{app:resources} and~\ref{app:inference} for details of how training and inference times are measured.

\subsubsection{Classification}
\label{sec:results-classification}
In Table~\ref{tab:classification-results}, \model{} ranks third against the baselines in mean AUROC and second in normalized AUPRC. It trails ReIMTS, the strongest baseline on both metrics, by 0.2 and 0.7~pp, respectively, while training $3.4\times$ faster by mean total training time (Table~\ref{tab:classification-training}).

The differences from the strongest baselines remain small on all three tasks. Unlike forecasting, classification does not show a clear advantage on datasets with fewer channels or lower sparsity (Table~\ref{tab:dataset-summary}); only two distinct source datasets are covered.
\begin{table}[!htb]
\centering
\caption{Classification test performance (higher is better): mean $\pm$ std over 5 runs. 10-\model{} (small) and 10-\model{} average predictions from 10 independently trained models; five independent ensemble groups are evaluated for each. Overall scores use arithmetic means across the three tasks, with AUPRC normalized by prevalence. \textbf{Bold}/\underline{underline} mark the best/second-best values across all displayed rows. \model{} trails the best baseline by 0.2 and 0.7 percentage points in mean AUROC and mean nAUPRC, respectively. The ensemble rows assess \model{}'s accuracy--compute trade-off; baselines are single models. Training costs and parameter counts appear in Table~\ref{tab:classification-training}; inference latency in Table~\ref{tab:classification-inference}.}
\label{tab:classification-results}
\par\vspace{\baselineskip}
\footnotesize
\resizebox{\linewidth}{!}{%
\setlength{\tabcolsep}{2pt}
\begin{tabular}{@{}lrrrrrrrr@{}}
\toprule
 & \multicolumn{2}{c}{\shortstack{MIMIC-III\\mortality}} & \multicolumn{2}{c}{\shortstack{P12\\mortality}} & \multicolumn{2}{c}{\shortstack{P12\\LOS $>3$d}} & \multicolumn{2}{c}{Overall mean} \\
\cmidrule(lr){2-3}\cmidrule(lr){4-5}\cmidrule(lr){6-7}\cmidrule(lr){8-9}
Method & \multicolumn{1}{c}{AUROC} & \multicolumn{1}{c}{AUPRC} & \multicolumn{1}{c}{AUROC} & \multicolumn{1}{c}{AUPRC} & \multicolumn{1}{c}{AUROC} & \multicolumn{1}{c}{AUPRC} & \multicolumn{1}{c}{AUROC} & \multicolumn{1}{c}{nAUPRC} \\
\midrule
\addlinespace[2pt]
\multicolumn{9}{@{}l}{\emph{Regular-input Transformers}} \\
iTransformer + LOCF & \tablenumber{9}{.9999}{\tableplain}{0}{.8323}\textsubscript{\tiny \ensuremath{\pm}\tablenumber{9}{.999}{\tableplain}{0}{.003}} & \tablenumber{9}{.9999}{\tableplain}{0}{.3851}\textsubscript{\tiny \ensuremath{\pm}\tablenumber{9}{.999}{\tableplain}{0}{.005}} & \tablenumber{9}{.9999}{\tableplain}{0}{.8348}\textsubscript{\tiny \ensuremath{\pm}\tablenumber{9}{.999}{\tableplain}{0}{.010}} & \tablenumber{9}{.9999}{\tableplain}{0}{.4922}\textsubscript{\tiny \ensuremath{\pm}\tablenumber{9}{.999}{\tableplain}{0}{.017}} & \tablenumber{9}{.9999}{\tableplain}{0}{.7622}\textsubscript{\tiny \ensuremath{\pm}\tablenumber{9}{.999}{\tableplain}{0}{.019}} & \tablenumber{9}{.9999}{\tableplain}{0}{.9781}\textsubscript{\tiny \ensuremath{\pm}\tablenumber{9}{.999}{\tableplain}{0}{.004}} & \tablenumber{9}{.9999}{\tableplain}{0}{.8098}\textsubscript{\tiny \ensuremath{\pm}\tablenumber{9}{.999}{\tableplain}{0}{.007}} & \tablenumber{9}{.9999}{\tableplain}{0}{.4604}\textsubscript{\tiny \ensuremath{\pm}\tablenumber{9}{.999}{\tableplain}{0}{.024}} \\
\bottomrule
\end{tabular}
}
\end{table}

\paragraph{Inference.}
At batch size 64, \model{} is $12.3\times$ faster than ReIMTS by mean latency across tasks (Table~\ref{tab:classification-inference}); at batch size 1, it is $2.0\times$ faster. The auxiliary reconstruction head is not needed for classification inference.

\FloatBarrier
\subsection{Accuracy--size trade-off}
\label{sec:results-size}
\model{} (small), a two-layer Transformer of width 32 with approximately 41k parameters for forecasting and 43k for classification, already achieves competitive performance. Among the evaluated baselines, it would rank third in forecasting MSE, first in MAE, and third in both classification metrics. Scaling the model further reduces forecasting MSE and MAE by 2.99\% and 2.83\%, respectively, and improves classification AUROC and nAUPRC by 0.55 and 1.04 percentage points. These results suggest that the competitiveness of \model{} does not rely on large model capacity. Ensembling ten compact models (10-\model{} (small)) further improves performance, outperforming all individual baselines on all four overall metrics while requiring fewer than 450k parameters in total.

\subsection{Ablation studies}
\label{sec:results-ablations}
Tables~\ref{tab:forecasting-ablation} and~\ref{tab:classification-ablation} report \model{} ablations with fixed selected architectures and optimization settings, without retuning. Input-content ablations zero the specified block. We compare learned rotations with fixed RoPE and no positional encoding (NoPE; \citealp{kazemnejad2023impact}), retaining timestamp input features. We distinguish masking-only training ($\lambda=0$, default $m$) from removing both masking and SSL ($\lambda=m=0$). Appendix~\ref{app:static} examines ways to incorporate static features. The differences below are descriptive; no statistical significance test is performed.

Time is encoded both in the token's time field and in timestamp-based rotary embeddings. Removing either the time field or the rotations (NoPE) only slightly reduces performance, whereas removing both hurts more on both tasks. This is consistent with partial redundancy between the two ways of encoding time.

\begin{table}[!htb]
\centering
\caption{Forecasting ablations (lower is better): test mean $\pm$ std over 5 seeds. Multiply both means and stds by their header scale. Overall errors are geometric means across the four datasets to account for their different orders of magnitude. All variants use \model{} with fixed architectures and optimization settings. \textbf{Bold}/\underline{underline} mark the best/second-best values in each column. Masking only sets $\lambda=0$ while retaining the default masking rate $m$; No masking or SSL sets both $\lambda=m=0$. Value and channel removal have large effects; RoPE and NoPE produce smaller changes.}
\label{tab:forecasting-ablation}
\par\vspace{\baselineskip}
\footnotesize
\resizebox{\linewidth}{!}{%
\setlength{\tabcolsep}{2pt}
\begin{tabular}{@{}lrrrrrrrrrr@{}}
\toprule
 & \multicolumn{2}{c}{MIMIC-III} & \multicolumn{2}{c}{P12} & \multicolumn{2}{c}{USHCN} & \multicolumn{2}{c}{Activity} & \multicolumn{2}{c}{\shortstack{Geometric\\mean}} \\
\cmidrule(lr){2-3}\cmidrule(lr){4-5}\cmidrule(lr){6-7}\cmidrule(lr){8-9}\cmidrule(lr){10-11}
Variant & \multicolumn{1}{c}{\shortstack{MSE\\$10^{-2}$}} & \multicolumn{1}{c}{\shortstack{MAE\\$10^{-2}$}} & \multicolumn{1}{c}{\shortstack{MSE\\$10^{-3}$}} & \multicolumn{1}{c}{\shortstack{MAE\\$10^{-2}$}} & \multicolumn{1}{c}{\shortstack{MSE\\$10^{-1}$}} & \multicolumn{1}{c}{\shortstack{MAE\\$10^{-1}$}} & \multicolumn{1}{c}{\shortstack{MSE\\$10^{-3}$}} & \multicolumn{1}{c}{\shortstack{MAE\\$10^{-2}$}} & \multicolumn{1}{c}{\shortstack{MSE\\$10^{-2}$}} & \multicolumn{1}{c}{\shortstack{MAE\\$10^{-2}$}} \\
\midrule
\model{} (default) & \tablenumber{9}{.999}{\tableplain}{0}{.729}\textsubscript{\tiny \ensuremath{\pm}\tablenumber{9}{.999}{\tableplain}{0}{.005}} & \tablenumber{9}{.999}{\tableplain}{4}{.276}\textsubscript{\tiny \ensuremath{\pm}\tablenumber{9}{.999}{\tableplain}{0}{.058}} & \tablenumber{9}{.999}{\tableplain}{3}{.588}\textsubscript{\tiny \ensuremath{\pm}\tablenumber{9}{.999}{\tableplain}{0}{.023}} & \tablenumber{9}{.999}{\tablebold}{3}{.158}\textsubscript{\tiny \ensuremath{\pm}\tablenumber{9}{.999}{\tableplain}{0}{.007}} & \tablenumber{9}{.999}{\tablebold}{4}{.678}\textsubscript{\tiny \ensuremath{\pm}\tablenumber{9}{.999}{\tableplain}{0}{.037}} & \tablenumber{9}{.999}{\tableplain}{2}{.666}\textsubscript{\tiny \ensuremath{\pm}\tablenumber{9}{.999}{\tableplain}{0}{.054}} & \tablenumber{99}{.999}{\tablebold}{2}{.623}\textsubscript{\tiny \ensuremath{\pm}\tablenumber{9}{.999}{\tableplain}{0}{.017}} & \tablenumber{9}{.999}{\tablebold}{3}{.031}\textsubscript{\tiny \ensuremath{\pm}\tablenumber{9}{.999}{\tableplain}{0}{.020}} & \tablenumber{9}{.999}{\tablebold}{1}{.338}\textsubscript{\tiny \ensuremath{\pm}\tablenumber{9}{.999}{\tableplain}{0}{.005}} & \tablenumber{99}{.999}{\tablebold}{5}{.748}\textsubscript{\tiny \ensuremath{\pm}\tablenumber{9}{.999}{\tableplain}{0}{.027}} \\
Without time & \tablenumber{9}{.999}{\tableplain}{0}{.730}\textsubscript{\tiny \ensuremath{\pm}\tablenumber{9}{.999}{\tableplain}{0}{.006}} & \tablenumber{9}{.999}{\tablebold}{4}{.264}\textsubscript{\tiny \ensuremath{\pm}\tablenumber{9}{.999}{\tableplain}{0}{.045}} & \tablenumber{9}{.999}{\tableunderline}{3}{.582}\textsubscript{\tiny \ensuremath{\pm}\tablenumber{9}{.999}{\tableplain}{0}{.022}} & \tablenumber{9}{.999}{\tableunderline}{3}{.167}\textsubscript{\tiny \ensuremath{\pm}\tablenumber{9}{.999}{\tableplain}{0}{.021}} & \tablenumber{9}{.999}{\tableplain}{4}{.703}\textsubscript{\tiny \ensuremath{\pm}\tablenumber{9}{.999}{\tableplain}{0}{.022}} & \tablenumber{9}{.999}{\tableunderline}{2}{.659}\textsubscript{\tiny \ensuremath{\pm}\tablenumber{9}{.999}{\tableplain}{0}{.054}} & \tablenumber{99}{.999}{\tableplain}{2}{.640}\textsubscript{\tiny \ensuremath{\pm}\tablenumber{9}{.999}{\tableplain}{0}{.029}} & \tablenumber{9}{.999}{\tableplain}{3}{.046}\textsubscript{\tiny \ensuremath{\pm}\tablenumber{9}{.999}{\tableplain}{0}{.022}} & \tablenumber{9}{.999}{\tableunderline}{1}{.342}\textsubscript{\tiny \ensuremath{\pm}\tablenumber{9}{.999}{\tableplain}{0}{.003}} & \tablenumber{99}{.999}{\tableunderline}{5}{.751}\textsubscript{\tiny \ensuremath{\pm}\tablenumber{9}{.999}{\tableplain}{0}{.034}} \\
Without horizon & \tablenumber{9}{.999}{\tableplain}{0}{.735}\textsubscript{\tiny \ensuremath{\pm}\tablenumber{9}{.999}{\tableplain}{0}{.008}} & \tablenumber{9}{.999}{\tableplain}{4}{.334}\textsubscript{\tiny \ensuremath{\pm}\tablenumber{9}{.999}{\tableplain}{0}{.027}} & \tablenumber{9}{.999}{\tableplain}{3}{.617}\textsubscript{\tiny \ensuremath{\pm}\tablenumber{9}{.999}{\tableplain}{0}{.039}} & \tablenumber{9}{.999}{\tableplain}{3}{.169}\textsubscript{\tiny \ensuremath{\pm}\tablenumber{9}{.999}{\tableplain}{0}{.014}} & \tablenumber{9}{.999}{\tableplain}{4}{.883}\textsubscript{\tiny \ensuremath{\pm}\tablenumber{9}{.999}{\tableplain}{0}{.015}} & \tablenumber{9}{.999}{\tableplain}{2}{.819}\textsubscript{\tiny \ensuremath{\pm}\tablenumber{9}{.999}{\tableplain}{0}{.063}} & \tablenumber{99}{.999}{\tableunderline}{2}{.629}\textsubscript{\tiny \ensuremath{\pm}\tablenumber{9}{.999}{\tableplain}{0}{.050}} & \tablenumber{9}{.999}{\tableplain}{3}{.045}\textsubscript{\tiny \ensuremath{\pm}\tablenumber{9}{.999}{\tableplain}{0}{.036}} & \tablenumber{9}{.999}{\tableplain}{1}{.359}\textsubscript{\tiny \ensuremath{\pm}\tablenumber{9}{.999}{\tableplain}{0}{.008}} & \tablenumber{99}{.999}{\tableplain}{5}{.859}\textsubscript{\tiny \ensuremath{\pm}\tablenumber{9}{.999}{\tableplain}{0}{.042}} \\
Without value & \tablenumber{9}{.999}{\tableplain}{0}{.928}\textsubscript{\tiny \ensuremath{\pm}\tablenumber{9}{.999}{\tableplain}{0}{.006}} & \tablenumber{9}{.999}{\tableplain}{5}{.465}\textsubscript{\tiny \ensuremath{\pm}\tablenumber{9}{.999}{\tableplain}{0}{.036}} & \tablenumber{9}{.999}{\tableplain}{6}{.030}\textsubscript{\tiny \ensuremath{\pm}\tablenumber{9}{.999}{\tableplain}{0}{.070}} & \tablenumber{9}{.999}{\tableplain}{4}{.615}\textsubscript{\tiny \ensuremath{\pm}\tablenumber{9}{.999}{\tableplain}{0}{.032}} & \tablenumber{9}{.999}{\tableplain}{7}{.948}\textsubscript{\tiny \ensuremath{\pm}\tablenumber{9}{.999}{\tableplain}{0}{.033}} & \tablenumber{9}{.999}{\tableplain}{4}{.791}\textsubscript{\tiny \ensuremath{\pm}\tablenumber{9}{.999}{\tableplain}{0}{.052}} & \tablenumber{99}{.999}{\tableplain}{14}{.421}\textsubscript{\tiny \ensuremath{\pm}\tablenumber{9}{.999}{\tableplain}{0}{.029}} & \tablenumber{9}{.999}{\tableplain}{9}{.265}\textsubscript{\tiny \ensuremath{\pm}\tablenumber{9}{.999}{\tableplain}{0}{.011}} & \tablenumber{9}{.999}{\tableplain}{2}{.830}\textsubscript{\tiny \ensuremath{\pm}\tablenumber{9}{.999}{\tableplain}{0}{.004}} & \tablenumber{99}{.999}{\tableplain}{10}{.286}\textsubscript{\tiny \ensuremath{\pm}\tablenumber{9}{.999}{\tableplain}{0}{.030}} \\
Without channel & \tablenumber{9}{.999}{\tableplain}{1}{.032}\textsubscript{\tiny \ensuremath{\pm}\tablenumber{9}{.999}{\tableplain}{0}{.001}} & \tablenumber{9}{.999}{\tableplain}{5}{.928}\textsubscript{\tiny \ensuremath{\pm}\tablenumber{9}{.999}{\tableplain}{0}{.049}} & \tablenumber{9}{.999}{\tableplain}{7}{.831}\textsubscript{\tiny \ensuremath{\pm}\tablenumber{9}{.999}{\tableplain}{0}{.035}} & \tablenumber{9}{.999}{\tableplain}{5}{.119}\textsubscript{\tiny \ensuremath{\pm}\tablenumber{9}{.999}{\tableplain}{0}{.041}} & \tablenumber{9}{.999}{\tableplain}{7}{.355}\textsubscript{\tiny \ensuremath{\pm}\tablenumber{9}{.999}{\tableplain}{0}{.024}} & \tablenumber{9}{.999}{\tableplain}{4}{.864}\textsubscript{\tiny \ensuremath{\pm}\tablenumber{9}{.999}{\tableplain}{0}{.032}} & \tablenumber{99}{.999}{\tableplain}{12}{.000}\textsubscript{\tiny \ensuremath{\pm}\tablenumber{9}{.999}{\tableplain}{0}{.037}} & \tablenumber{9}{.999}{\tableplain}{8}{.413}\textsubscript{\tiny \ensuremath{\pm}\tablenumber{9}{.999}{\tableplain}{0}{.020}} & \tablenumber{9}{.999}{\tableplain}{2}{.906}\textsubscript{\tiny \ensuremath{\pm}\tablenumber{9}{.999}{\tableplain}{0}{.004}} & \tablenumber{99}{.999}{\tableplain}{10}{.556}\textsubscript{\tiny \ensuremath{\pm}\tablenumber{9}{.999}{\tableplain}{0}{.053}} \\
NoPE & \tablenumber{9}{.999}{\tableunderline}{0}{.728}\textsubscript{\tiny \ensuremath{\pm}\tablenumber{9}{.999}{\tableplain}{0}{.007}} & \tablenumber{9}{.999}{\tableunderline}{4}{.266}\textsubscript{\tiny \ensuremath{\pm}\tablenumber{9}{.999}{\tableplain}{0}{.032}} & \tablenumber{9}{.999}{\tablebold}{3}{.568}\textsubscript{\tiny \ensuremath{\pm}\tablenumber{9}{.999}{\tableplain}{0}{.015}} & \tablenumber{9}{.999}{\tableplain}{3}{.168}\textsubscript{\tiny \ensuremath{\pm}\tablenumber{9}{.999}{\tableplain}{0}{.015}} & \tablenumber{9}{.999}{\tableplain}{4}{.713}\textsubscript{\tiny \ensuremath{\pm}\tablenumber{9}{.999}{\tableplain}{0}{.029}} & \tablenumber{9}{.999}{\tableplain}{2}{.671}\textsubscript{\tiny \ensuremath{\pm}\tablenumber{9}{.999}{\tableplain}{0}{.041}} & \tablenumber{99}{.999}{\tableplain}{2}{.674}\textsubscript{\tiny \ensuremath{\pm}\tablenumber{9}{.999}{\tableplain}{0}{.045}} & \tablenumber{9}{.999}{\tableplain}{3}{.074}\textsubscript{\tiny \ensuremath{\pm}\tablenumber{9}{.999}{\tableplain}{0}{.017}} & \tablenumber{9}{.999}{\tableplain}{1}{.345}\textsubscript{\tiny \ensuremath{\pm}\tablenumber{9}{.999}{\tableplain}{0}{.005}} & \tablenumber{99}{.999}{\tableplain}{5}{.772}\textsubscript{\tiny \ensuremath{\pm}\tablenumber{9}{.999}{\tableplain}{0}{.028}} \\
RoPE & \tablenumber{9}{.999}{\tableplain}{0}{.740}\textsubscript{\tiny \ensuremath{\pm}\tablenumber{9}{.999}{\tableplain}{0}{.006}} & \tablenumber{9}{.999}{\tableplain}{4}{.301}\textsubscript{\tiny \ensuremath{\pm}\tablenumber{9}{.999}{\tableplain}{0}{.027}} & \tablenumber{9}{.999}{\tableplain}{3}{.614}\textsubscript{\tiny \ensuremath{\pm}\tablenumber{9}{.999}{\tableplain}{0}{.029}} & \tablenumber{9}{.999}{\tableplain}{3}{.186}\textsubscript{\tiny \ensuremath{\pm}\tablenumber{9}{.999}{\tableplain}{0}{.020}} & \tablenumber{9}{.999}{\tableunderline}{4}{.699}\textsubscript{\tiny \ensuremath{\pm}\tablenumber{9}{.999}{\tableplain}{0}{.020}} & \tablenumber{9}{.999}{\tableplain}{2}{.701}\textsubscript{\tiny \ensuremath{\pm}\tablenumber{9}{.999}{\tableplain}{0}{.057}} & \tablenumber{99}{.999}{\tableplain}{2}{.655}\textsubscript{\tiny \ensuremath{\pm}\tablenumber{9}{.999}{\tableplain}{0}{.042}} & \tablenumber{9}{.999}{\tableunderline}{3}{.044}\textsubscript{\tiny \ensuremath{\pm}\tablenumber{9}{.999}{\tableplain}{0}{.031}} & \tablenumber{9}{.999}{\tableplain}{1}{.351}\textsubscript{\tiny \ensuremath{\pm}\tablenumber{9}{.999}{\tableplain}{0}{.005}} & \tablenumber{99}{.999}{\tableplain}{5}{.794}\textsubscript{\tiny \ensuremath{\pm}\tablenumber{9}{.999}{\tableplain}{0}{.042}} \\
NoPE + without time & \tablenumber{9}{.999}{\tableplain}{0}{.735}\textsubscript{\tiny \ensuremath{\pm}\tablenumber{9}{.999}{\tableplain}{0}{.006}} & \tablenumber{9}{.999}{\tableplain}{4}{.358}\textsubscript{\tiny \ensuremath{\pm}\tablenumber{9}{.999}{\tableplain}{0}{.057}} & \tablenumber{9}{.999}{\tableplain}{3}{.591}\textsubscript{\tiny \ensuremath{\pm}\tablenumber{9}{.999}{\tableplain}{0}{.023}} & \tablenumber{9}{.999}{\tableplain}{3}{.199}\textsubscript{\tiny \ensuremath{\pm}\tablenumber{9}{.999}{\tableplain}{0}{.022}} & \tablenumber{9}{.999}{\tableplain}{4}{.955}\textsubscript{\tiny \ensuremath{\pm}\tablenumber{9}{.999}{\tableplain}{0}{.041}} & \tablenumber{9}{.999}{\tableplain}{2}{.896}\textsubscript{\tiny \ensuremath{\pm}\tablenumber{9}{.999}{\tableplain}{0}{.031}} & \tablenumber{99}{.999}{\tableplain}{2}{.680}\textsubscript{\tiny \ensuremath{\pm}\tablenumber{9}{.999}{\tableplain}{0}{.027}} & \tablenumber{9}{.999}{\tableplain}{3}{.083}\textsubscript{\tiny \ensuremath{\pm}\tablenumber{9}{.999}{\tableplain}{0}{.023}} & \tablenumber{9}{.999}{\tableplain}{1}{.368}\textsubscript{\tiny \ensuremath{\pm}\tablenumber{9}{.999}{\tableplain}{0}{.007}} & \tablenumber{99}{.999}{\tableplain}{5}{.940}\textsubscript{\tiny \ensuremath{\pm}\tablenumber{9}{.999}{\tableplain}{0}{.026}} \\
Masking only ($\lambda=0$) & \tablenumber{9}{.999}{\tableunderline}{0}{.728}\textsubscript{\tiny \ensuremath{\pm}\tablenumber{9}{.999}{\tableplain}{0}{.006}} & \tablenumber{9}{.999}{\tableplain}{4}{.308}\textsubscript{\tiny \ensuremath{\pm}\tablenumber{9}{.999}{\tableplain}{0}{.120}} & \tablenumber{9}{.999}{\tableplain}{3}{.613}\textsubscript{\tiny \ensuremath{\pm}\tablenumber{9}{.999}{\tableplain}{0}{.043}} & \tablenumber{9}{.999}{\tableplain}{3}{.178}\textsubscript{\tiny \ensuremath{\pm}\tablenumber{9}{.999}{\tableplain}{0}{.007}} & \tablenumber{9}{.999}{\tableplain}{4}{.790}\textsubscript{\tiny \ensuremath{\pm}\tablenumber{9}{.999}{\tableplain}{0}{.027}} & \tablenumber{9}{.999}{\tableplain}{2}{.765}\textsubscript{\tiny \ensuremath{\pm}\tablenumber{9}{.999}{\tableplain}{0}{.077}} & \tablenumber{99}{.999}{\tableplain}{2}{.654}\textsubscript{\tiny \ensuremath{\pm}\tablenumber{9}{.999}{\tableplain}{0}{.012}} & \tablenumber{9}{.999}{\tableplain}{3}{.056}\textsubscript{\tiny \ensuremath{\pm}\tablenumber{9}{.999}{\tableplain}{0}{.024}} & \tablenumber{9}{.999}{\tableplain}{1}{.352}\textsubscript{\tiny \ensuremath{\pm}\tablenumber{9}{.999}{\tableplain}{0}{.007}} & \tablenumber{99}{.999}{\tableplain}{5}{.832}\textsubscript{\tiny \ensuremath{\pm}\tablenumber{9}{.999}{\tableplain}{0}{.051}} \\
No masking or SSL & \tablenumber{9}{.999}{\tableplain}{0}{.737}\textsubscript{\tiny \ensuremath{\pm}\tablenumber{9}{.999}{\tableplain}{0}{.006}} & \tablenumber{9}{.999}{\tableplain}{4}{.321}\textsubscript{\tiny \ensuremath{\pm}\tablenumber{9}{.999}{\tableplain}{0}{.064}} & \tablenumber{9}{.999}{\tableplain}{3}{.684}\textsubscript{\tiny \ensuremath{\pm}\tablenumber{9}{.999}{\tableplain}{0}{.034}} & \tablenumber{9}{.999}{\tableplain}{3}{.222}\textsubscript{\tiny \ensuremath{\pm}\tablenumber{9}{.999}{\tableplain}{0}{.028}} & \tablenumber{9}{.999}{\tableplain}{4}{.851}\textsubscript{\tiny \ensuremath{\pm}\tablenumber{9}{.999}{\tableplain}{0}{.035}} & \tablenumber{9}{.999}{\tableplain}{2}{.815}\textsubscript{\tiny \ensuremath{\pm}\tablenumber{9}{.999}{\tableplain}{0}{.062}} & \tablenumber{99}{.999}{\tableplain}{2}{.727}\textsubscript{\tiny \ensuremath{\pm}\tablenumber{9}{.999}{\tableplain}{0}{.009}} & \tablenumber{9}{.999}{\tableplain}{3}{.091}\textsubscript{\tiny \ensuremath{\pm}\tablenumber{9}{.999}{\tableplain}{0}{.024}} & \tablenumber{9}{.999}{\tableplain}{1}{.377}\textsubscript{\tiny \ensuremath{\pm}\tablenumber{9}{.999}{\tableplain}{0}{.007}} & \tablenumber{99}{.999}{\tableplain}{5}{.899}\textsubscript{\tiny \ensuremath{\pm}\tablenumber{9}{.999}{\tableplain}{0}{.036}} \\
Full-width addition & \tablenumber{9}{.999}{\tablebold}{0}{.726}\textsubscript{\tiny \ensuremath{\pm}\tablenumber{9}{.999}{\tableplain}{0}{.007}} & \tablenumber{9}{.999}{\tableplain}{4}{.286}\textsubscript{\tiny \ensuremath{\pm}\tablenumber{9}{.999}{\tableplain}{0}{.038}} & \tablenumber{9}{.999}{\tableplain}{3}{.615}\textsubscript{\tiny \ensuremath{\pm}\tablenumber{9}{.999}{\tableplain}{0}{.061}} & \tablenumber{9}{.999}{\tableplain}{3}{.200}\textsubscript{\tiny \ensuremath{\pm}\tablenumber{9}{.999}{\tableplain}{0}{.033}} & \tablenumber{9}{.999}{\tableplain}{4}{.735}\textsubscript{\tiny \ensuremath{\pm}\tablenumber{9}{.999}{\tableplain}{0}{.028}} & \tablenumber{9}{.999}{\tablebold}{2}{.649}\textsubscript{\tiny \ensuremath{\pm}\tablenumber{9}{.999}{\tableplain}{0}{.041}} & \tablenumber{99}{.999}{\tableplain}{2}{.632}\textsubscript{\tiny \ensuremath{\pm}\tablenumber{9}{.999}{\tableplain}{0}{.032}} & \tablenumber{9}{.999}{\tablebold}{3}{.031}\textsubscript{\tiny \ensuremath{\pm}\tablenumber{9}{.999}{\tableplain}{0}{.028}} & \tablenumber{9}{.999}{\tableplain}{1}{.345}\textsubscript{\tiny \ensuremath{\pm}\tablenumber{9}{.999}{\tableplain}{0}{.002}} & \tablenumber{99}{.999}{\tableplain}{5}{.761}\textsubscript{\tiny \ensuremath{\pm}\tablenumber{9}{.999}{\tableplain}{0}{.038}} \\
\bottomrule
\end{tabular}
}
\end{table}

\begin{table}[!htb]
\centering
\caption{Classification ablations (higher is better): test mean $\pm$ std over 5 seeds. Overall scores use arithmetic means across the three tasks, with AUPRC normalized by prevalence. All variants use \model{} with fixed architectures and optimization settings. \textbf{Bold}/\underline{underline} mark the best/second-best values in each column. Masking only sets $\lambda=0$ while retaining the default masking rate $m$; No masking or SSL sets both $\lambda=m=0$. CLS denotes a classification token. Value and channel removal have large effects; RoPE and NoPE produce smaller changes.}
\label{tab:classification-ablation}
\par\vspace{\baselineskip}
\footnotesize
\resizebox{\linewidth}{!}{%
\setlength{\tabcolsep}{2pt}
\begin{tabular}{@{}lrrrrrrrr@{}}
\toprule
 & \multicolumn{2}{c}{\shortstack{MIMIC-III\\mortality}} & \multicolumn{2}{c}{\shortstack{P12\\mortality}} & \multicolumn{2}{c}{\shortstack{P12\\LOS $>3$d}} & \multicolumn{2}{c}{Overall mean} \\
\cmidrule(lr){2-3}\cmidrule(lr){4-5}\cmidrule(lr){6-7}\cmidrule(lr){8-9}
Variant & \multicolumn{1}{c}{AUROC} & \multicolumn{1}{c}{AUPRC} & \multicolumn{1}{c}{AUROC} & \multicolumn{1}{c}{AUPRC} & \multicolumn{1}{c}{AUROC} & \multicolumn{1}{c}{AUPRC} & \multicolumn{1}{c}{AUROC} & \multicolumn{1}{c}{nAUPRC} \\
\midrule
\model{} (default) & \tablenumber{9}{.9999}{\tablebold}{0}{.8481}\textsubscript{\tiny \ensuremath{\pm}\tablenumber{9}{.999}{\tableplain}{0}{.003}} & \tablenumber{9}{.9999}{\tablebold}{0}{.4062}\textsubscript{\tiny \ensuremath{\pm}\tablenumber{9}{.999}{\tableplain}{0}{.008}} & \tablenumber{9}{.9999}{\tablebold}{0}{.8596}\textsubscript{\tiny \ensuremath{\pm}\tablenumber{9}{.999}{\tableplain}{0}{.006}} & \tablenumber{9}{.9999}{\tableplain}{0}{.5348}\textsubscript{\tiny \ensuremath{\pm}\tablenumber{9}{.999}{\tableplain}{0}{.019}} & \tablenumber{9}{.9999}{\tablebold}{0}{.8309}\textsubscript{\tiny \ensuremath{\pm}\tablenumber{9}{.999}{\tableplain}{0}{.009}} & \tablenumber{9}{.9999}{\tablebold}{0}{.9858}\textsubscript{\tiny \ensuremath{\pm}\tablenumber{9}{.999}{\tableplain}{0}{.001}} & \tablenumber{9}{.9999}{\tablebold}{0}{.8462}\textsubscript{\tiny \ensuremath{\pm}\tablenumber{9}{.999}{\tableplain}{0}{.005}} & \tablenumber{9}{.9999}{\tablebold}{0}{.5251}\textsubscript{\tiny \ensuremath{\pm}\tablenumber{9}{.999}{\tableplain}{0}{.013}} \\
Without time & \tablenumber{9}{.9999}{\tableunderline}{0}{.8450}\textsubscript{\tiny \ensuremath{\pm}\tablenumber{9}{.999}{\tableplain}{0}{.003}} & \tablenumber{9}{.9999}{\tableunderline}{0}{.4057}\textsubscript{\tiny \ensuremath{\pm}\tablenumber{9}{.999}{\tableplain}{0}{.007}} & \tablenumber{9}{.9999}{\tableplain}{0}{.8555}\textsubscript{\tiny \ensuremath{\pm}\tablenumber{9}{.999}{\tableplain}{0}{.001}} & \tablenumber{9}{.9999}{\tableplain}{0}{.5320}\textsubscript{\tiny \ensuremath{\pm}\tablenumber{9}{.999}{\tableplain}{0}{.010}} & \tablenumber{9}{.9999}{\tableunderline}{0}{.8278}\textsubscript{\tiny \ensuremath{\pm}\tablenumber{9}{.999}{\tableplain}{0}{.016}} & \tablenumber{9}{.9999}{\tableunderline}{0}{.9856}\textsubscript{\tiny \ensuremath{\pm}\tablenumber{9}{.999}{\tableplain}{0}{.002}} & \tablenumber{9}{.9999}{\tableunderline}{0}{.8428}\textsubscript{\tiny \ensuremath{\pm}\tablenumber{9}{.999}{\tableplain}{0}{.006}} & \tablenumber{9}{.9999}{\tableunderline}{0}{.5228}\textsubscript{\tiny \ensuremath{\pm}\tablenumber{9}{.999}{\tableplain}{0}{.013}} \\
Without value & \tablenumber{9}{.9999}{\tableplain}{0}{.7830}\textsubscript{\tiny \ensuremath{\pm}\tablenumber{9}{.999}{\tableplain}{0}{.004}} & \tablenumber{9}{.9999}{\tableplain}{0}{.2823}\textsubscript{\tiny \ensuremath{\pm}\tablenumber{9}{.999}{\tableplain}{0}{.009}} & \tablenumber{9}{.9999}{\tableplain}{0}{.7670}\textsubscript{\tiny \ensuremath{\pm}\tablenumber{9}{.999}{\tableplain}{0}{.010}} & \tablenumber{9}{.9999}{\tableplain}{0}{.3046}\textsubscript{\tiny \ensuremath{\pm}\tablenumber{9}{.999}{\tableplain}{0}{.013}} & \tablenumber{9}{.9999}{\tableplain}{0}{.7778}\textsubscript{\tiny \ensuremath{\pm}\tablenumber{9}{.999}{\tableplain}{0}{.009}} & \tablenumber{9}{.9999}{\tableplain}{0}{.9793}\textsubscript{\tiny \ensuremath{\pm}\tablenumber{9}{.999}{\tableplain}{0}{.002}} & \tablenumber{9}{.9999}{\tableplain}{0}{.7759}\textsubscript{\tiny \ensuremath{\pm}\tablenumber{9}{.999}{\tableplain}{0}{.006}} & \tablenumber{9}{.9999}{\tableplain}{0}{.3559}\textsubscript{\tiny \ensuremath{\pm}\tablenumber{9}{.999}{\tableplain}{0}{.013}} \\
Without channel & \tablenumber{9}{.9999}{\tableplain}{0}{.8180}\textsubscript{\tiny \ensuremath{\pm}\tablenumber{9}{.999}{\tableplain}{0}{.006}} & \tablenumber{9}{.9999}{\tableplain}{0}{.3503}\textsubscript{\tiny \ensuremath{\pm}\tablenumber{9}{.999}{\tableplain}{0}{.008}} & \tablenumber{9}{.9999}{\tableplain}{0}{.8265}\textsubscript{\tiny \ensuremath{\pm}\tablenumber{9}{.999}{\tableplain}{0}{.025}} & \tablenumber{9}{.9999}{\tableplain}{0}{.4658}\textsubscript{\tiny \ensuremath{\pm}\tablenumber{9}{.999}{\tableplain}{0}{.051}} & \tablenumber{9}{.9999}{\tableplain}{0}{.7770}\textsubscript{\tiny \ensuremath{\pm}\tablenumber{9}{.999}{\tableplain}{0}{.015}} & \tablenumber{9}{.9999}{\tableplain}{0}{.9801}\textsubscript{\tiny \ensuremath{\pm}\tablenumber{9}{.999}{\tableplain}{0}{.002}} & \tablenumber{9}{.9999}{\tableplain}{0}{.8071}\textsubscript{\tiny \ensuremath{\pm}\tablenumber{9}{.999}{\tableplain}{0}{.013}} & \tablenumber{9}{.9999}{\tableplain}{0}{.4479}\textsubscript{\tiny \ensuremath{\pm}\tablenumber{9}{.999}{\tableplain}{0}{.026}} \\
NoPE & \tablenumber{9}{.9999}{\tableplain}{0}{.8382}\textsubscript{\tiny \ensuremath{\pm}\tablenumber{9}{.999}{\tableplain}{0}{.004}} & \tablenumber{9}{.9999}{\tableplain}{0}{.3926}\textsubscript{\tiny \ensuremath{\pm}\tablenumber{9}{.999}{\tableplain}{0}{.006}} & \tablenumber{9}{.9999}{\tableunderline}{0}{.8570}\textsubscript{\tiny \ensuremath{\pm}\tablenumber{9}{.999}{\tableplain}{0}{.004}} & \tablenumber{9}{.9999}{\tableplain}{0}{.5317}\textsubscript{\tiny \ensuremath{\pm}\tablenumber{9}{.999}{\tableplain}{0}{.011}} & \tablenumber{9}{.9999}{\tableplain}{0}{.8263}\textsubscript{\tiny \ensuremath{\pm}\tablenumber{9}{.999}{\tableplain}{0}{.010}} & \tablenumber{9}{.9999}{\tableplain}{0}{.9851}\textsubscript{\tiny \ensuremath{\pm}\tablenumber{9}{.999}{\tableplain}{0}{.001}} & \tablenumber{9}{.9999}{\tableplain}{0}{.8405}\textsubscript{\tiny \ensuremath{\pm}\tablenumber{9}{.999}{\tableplain}{0}{.002}} & \tablenumber{9}{.9999}{\tableplain}{0}{.5153}\textsubscript{\tiny \ensuremath{\pm}\tablenumber{9}{.999}{\tableplain}{0}{.006}} \\
RoPE & \tablenumber{9}{.9999}{\tableplain}{0}{.8412}\textsubscript{\tiny \ensuremath{\pm}\tablenumber{9}{.999}{\tableplain}{0}{.003}} & \tablenumber{9}{.9999}{\tableplain}{0}{.3931}\textsubscript{\tiny \ensuremath{\pm}\tablenumber{9}{.999}{\tableplain}{0}{.009}} & \tablenumber{9}{.9999}{\tableplain}{0}{.8569}\textsubscript{\tiny \ensuremath{\pm}\tablenumber{9}{.999}{\tableplain}{0}{.004}} & \tablenumber{9}{.9999}{\tablebold}{0}{.5389}\textsubscript{\tiny \ensuremath{\pm}\tablenumber{9}{.999}{\tableplain}{0}{.012}} & \tablenumber{9}{.9999}{\tableplain}{0}{.8268}\textsubscript{\tiny \ensuremath{\pm}\tablenumber{9}{.999}{\tableplain}{0}{.004}} & \tablenumber{9}{.9999}{\tableplain}{0}{.9850}\textsubscript{\tiny \ensuremath{\pm}\tablenumber{9}{.999}{\tableplain}{0}{.001}} & \tablenumber{9}{.9999}{\tableplain}{0}{.8416}\textsubscript{\tiny \ensuremath{\pm}\tablenumber{9}{.999}{\tableplain}{0}{.002}} & \tablenumber{9}{.9999}{\tableplain}{0}{.5180}\textsubscript{\tiny \ensuremath{\pm}\tablenumber{9}{.999}{\tableplain}{0}{.003}} \\
NoPE + without time & \tablenumber{9}{.9999}{\tableplain}{0}{.8329}\textsubscript{\tiny \ensuremath{\pm}\tablenumber{9}{.999}{\tableplain}{0}{.003}} & \tablenumber{9}{.9999}{\tableplain}{0}{.3876}\textsubscript{\tiny \ensuremath{\pm}\tablenumber{9}{.999}{\tableplain}{0}{.010}} & \tablenumber{9}{.9999}{\tableplain}{0}{.8480}\textsubscript{\tiny \ensuremath{\pm}\tablenumber{9}{.999}{\tableplain}{0}{.004}} & \tablenumber{9}{.9999}{\tableplain}{0}{.5105}\textsubscript{\tiny \ensuremath{\pm}\tablenumber{9}{.999}{\tableplain}{0}{.012}} & \tablenumber{9}{.9999}{\tableplain}{0}{.8033}\textsubscript{\tiny \ensuremath{\pm}\tablenumber{9}{.999}{\tableplain}{0}{.011}} & \tablenumber{9}{.9999}{\tableplain}{0}{.9834}\textsubscript{\tiny \ensuremath{\pm}\tablenumber{9}{.999}{\tableplain}{0}{.001}} & \tablenumber{9}{.9999}{\tableplain}{0}{.8281}\textsubscript{\tiny \ensuremath{\pm}\tablenumber{9}{.999}{\tableplain}{0}{.003}} & \tablenumber{9}{.9999}{\tableplain}{0}{.4963}\textsubscript{\tiny \ensuremath{\pm}\tablenumber{9}{.999}{\tableplain}{0}{.006}} \\
Masking only ($\lambda=0$) & \tablenumber{9}{.9999}{\tableplain}{0}{.8021}\textsubscript{\tiny \ensuremath{\pm}\tablenumber{9}{.999}{\tableplain}{0}{.020}} & \tablenumber{9}{.9999}{\tableplain}{0}{.3196}\textsubscript{\tiny \ensuremath{\pm}\tablenumber{9}{.999}{\tableplain}{0}{.031}} & \tablenumber{9}{.9999}{\tableplain}{0}{.8228}\textsubscript{\tiny \ensuremath{\pm}\tablenumber{9}{.999}{\tableplain}{0}{.015}} & \tablenumber{9}{.9999}{\tableplain}{0}{.4247}\textsubscript{\tiny \ensuremath{\pm}\tablenumber{9}{.999}{\tableplain}{0}{.044}} & \tablenumber{9}{.9999}{\tableplain}{0}{.7960}\textsubscript{\tiny \ensuremath{\pm}\tablenumber{9}{.999}{\tableplain}{0}{.006}} & \tablenumber{9}{.9999}{\tableplain}{0}{.9819}\textsubscript{\tiny \ensuremath{\pm}\tablenumber{9}{.999}{\tableplain}{0}{.001}} & \tablenumber{9}{.9999}{\tableplain}{0}{.8070}\textsubscript{\tiny \ensuremath{\pm}\tablenumber{9}{.999}{\tableplain}{0}{.011}} & \tablenumber{9}{.9999}{\tableplain}{0}{.4303}\textsubscript{\tiny \ensuremath{\pm}\tablenumber{9}{.999}{\tableplain}{0}{.025}} \\
No masking or SSL & \tablenumber{9}{.9999}{\tableplain}{0}{.8211}\textsubscript{\tiny \ensuremath{\pm}\tablenumber{9}{.999}{\tableplain}{0}{.008}} & \tablenumber{9}{.9999}{\tableplain}{0}{.3536}\textsubscript{\tiny \ensuremath{\pm}\tablenumber{9}{.999}{\tableplain}{0}{.009}} & \tablenumber{9}{.9999}{\tableplain}{0}{.8319}\textsubscript{\tiny \ensuremath{\pm}\tablenumber{9}{.999}{\tableplain}{0}{.007}} & \tablenumber{9}{.9999}{\tableplain}{0}{.4655}\textsubscript{\tiny \ensuremath{\pm}\tablenumber{9}{.999}{\tableplain}{0}{.014}} & \tablenumber{9}{.9999}{\tableplain}{0}{.7885}\textsubscript{\tiny \ensuremath{\pm}\tablenumber{9}{.999}{\tableplain}{0}{.016}} & \tablenumber{9}{.9999}{\tableplain}{0}{.9799}\textsubscript{\tiny \ensuremath{\pm}\tablenumber{9}{.999}{\tableplain}{0}{.001}} & \tablenumber{9}{.9999}{\tableplain}{0}{.8138}\textsubscript{\tiny \ensuremath{\pm}\tablenumber{9}{.999}{\tableplain}{0}{.005}} & \tablenumber{9}{.9999}{\tableplain}{0}{.4480}\textsubscript{\tiny \ensuremath{\pm}\tablenumber{9}{.999}{\tableplain}{0}{.007}} \\
CLS token & \tablenumber{9}{.9999}{\tableplain}{0}{.8267}\textsubscript{\tiny \ensuremath{\pm}\tablenumber{9}{.999}{\tableplain}{0}{.007}} & \tablenumber{9}{.9999}{\tableplain}{0}{.3744}\textsubscript{\tiny \ensuremath{\pm}\tablenumber{9}{.999}{\tableplain}{0}{.015}} & \tablenumber{9}{.9999}{\tableplain}{0}{.8360}\textsubscript{\tiny \ensuremath{\pm}\tablenumber{9}{.999}{\tableplain}{0}{.007}} & \tablenumber{9}{.9999}{\tableplain}{0}{.5169}\textsubscript{\tiny \ensuremath{\pm}\tablenumber{9}{.999}{\tableplain}{0}{.016}} & \tablenumber{9}{.9999}{\tableplain}{0}{.8064}\textsubscript{\tiny \ensuremath{\pm}\tablenumber{9}{.999}{\tableplain}{0}{.012}} & \tablenumber{9}{.9999}{\tableplain}{0}{.9827}\textsubscript{\tiny \ensuremath{\pm}\tablenumber{9}{.999}{\tableplain}{0}{.002}} & \tablenumber{9}{.9999}{\tableplain}{0}{.8230}\textsubscript{\tiny \ensuremath{\pm}\tablenumber{9}{.999}{\tableplain}{0}{.007}} & \tablenumber{9}{.9999}{\tableplain}{0}{.4902}\textsubscript{\tiny \ensuremath{\pm}\tablenumber{9}{.999}{\tableplain}{0}{.018}} \\
Global max pooling & \tablenumber{9}{.9999}{\tableplain}{0}{.8404}\textsubscript{\tiny \ensuremath{\pm}\tablenumber{9}{.999}{\tableplain}{0}{.004}} & \tablenumber{9}{.9999}{\tableplain}{0}{.4010}\textsubscript{\tiny \ensuremath{\pm}\tablenumber{9}{.999}{\tableplain}{0}{.014}} & \tablenumber{9}{.9999}{\tableplain}{0}{.8555}\textsubscript{\tiny \ensuremath{\pm}\tablenumber{9}{.999}{\tableplain}{0}{.004}} & \tablenumber{9}{.9999}{\tableunderline}{0}{.5381}\textsubscript{\tiny \ensuremath{\pm}\tablenumber{9}{.999}{\tableplain}{0}{.016}} & \tablenumber{9}{.9999}{\tableplain}{0}{.8089}\textsubscript{\tiny \ensuremath{\pm}\tablenumber{9}{.999}{\tableplain}{0}{.005}} & \tablenumber{9}{.9999}{\tableplain}{0}{.9831}\textsubscript{\tiny \ensuremath{\pm}\tablenumber{9}{.999}{\tableplain}{0}{.001}} & \tablenumber{9}{.9999}{\tableplain}{0}{.8349}\textsubscript{\tiny \ensuremath{\pm}\tablenumber{9}{.999}{\tableplain}{0}{.001}} & \tablenumber{9}{.9999}{\tableplain}{0}{.5102}\textsubscript{\tiny \ensuremath{\pm}\tablenumber{9}{.999}{\tableplain}{0}{.003}} \\
\bottomrule
\end{tabular}
}
\end{table}

\subsubsection{Forecasting}
\label{sec:results-ablation-forecasting}
Removing value or channel content roughly doubles mean MSE and MAE (Table~\ref{tab:forecasting-ablation}). Fixed RoPE and NoPE remain within 1\% of the default on both mean errors when timestamp input features are retained. Despite these small forecasting differences, we retain LeRoPE for its classification gains and to keep a shared backbone design across both tasks. Masking and SSL also have a modest effect on forecasting: removing reconstruction, with or without input masking, increases both mean errors by less than 3\%.

\subsubsection{Classification}
\label{sec:results-ablation-classification}
As in forecasting, value and channel content matter: removing them lowers mean AUROC by 7.0 and 3.9~pp, respectively (Table~\ref{tab:classification-ablation}). Joint masked reconstruction is more useful for classification than for forecasting: removing both masking and SSL lowers mean AUROC by 3.2~pp and normalized AUPRC by 7.7~pp. Retaining masking without reconstruction performs even worse than removing both. This suggests that the benefit comes from reconstruction supervision, rather than masking alone as data augmentation.

\FloatBarrier
\subsection{Ensembles}
\flushbottom
\label{sec:results-ensembles}
Tables~\ref{tab:forecasting-results} and~\ref{tab:classification-results} compare both model sizes with their respective ten-model ensembles under the same selected settings to analyze the accuracy--compute trade-off. Ensemble predictions are the arithmetic mean of the ten models' decoded forecast values or classification probabilities, and metrics are computed from these averaged predictions. Relative to a single \model{}, averaging ten models reduces mean forecasting MSE by 4.46\% and MAE by 2.49\%. Classification mean AUROC increases by 1.00~pp and normalized AUPRC by 2.24~pp. These gains require training and evaluating ten models per ensemble, rather than one. They show the benefit of prediction averaging within \model{}, not superiority over competing approaches under matched computation. Appendix~\ref{app:ensemble-size} shows curves up to 100 models for each task.

\FloatBarrier

\section{Discussion}
\label{sec:discussion}

\paragraph{Ensembles.}
\model{}'s short training time makes ensembles of independent models practical, trading additional training and inference computation for accuracy on both tasks (Tables~\ref{tab:forecasting-results} and~\ref{tab:classification-results}), with diminishing returns beyond ten models (Appendix~\ref{app:ensemble-size}). Other methods may also benefit; this study assesses the trade-off within \model{}, not across methods.

\begin{figure}[!ht]
    \centering
    \includegraphics[width=\linewidth]{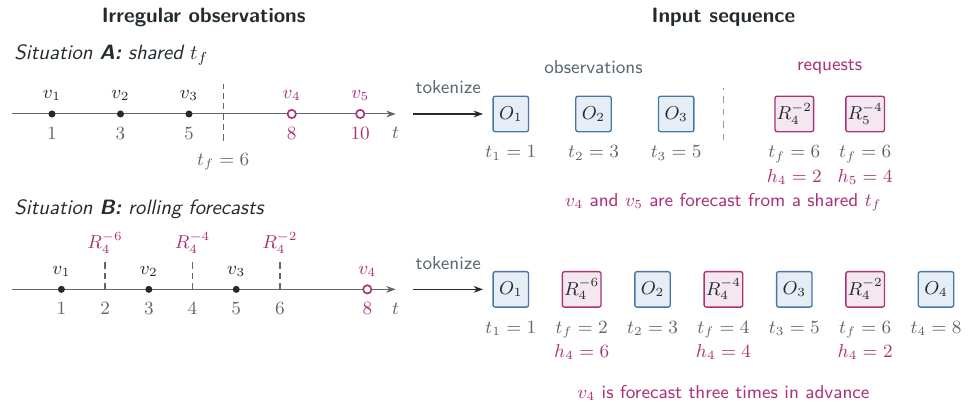}
    \caption{Flexible requests for one channel (times in hours). $O$ and $R$ denote observation and request tokens; $R_i^{-h}$ requests $v_i$ $h$ hours ahead. Situation \textbf{\textit{A:}} A shared origin $t_f=6$ predicts $v_4,v_5$ at 8 and 10, as in Figure~\ref{fig:forecasting}. Situation \textbf{\textit{B:}} Origins 2, 4, and 6 predict $v_4$ at 8 using only preceding observations. Only situation \textbf{\textit{A}} is evaluated.}
    \label{fig:recurrent-requests}
\end{figure}

\paragraph{Flexibility of request tokens for forecasting.}
Request content and placement let the same model express different forecasting tasks. Requests following observations at a shared forecast origin $t_f$ give the window forecasts in Figure~\ref{fig:forecasting}, shown as situation A in Figure~\ref{fig:recurrent-requests}. Interleaving requests with observations allows rolling predictions, each using only observations available at its origin. Situation B illustrates this for one channel: requests at $t_f=2,4,6$ hours predict the value at 8 hours with horizons $h=6,4,2$, incorporating new observations. In general, a request at $t_f=t_i-h_i$ predicts the target at $t_i$. Fixed horizons and requests every $X$ hours predict successive future values; feeding predictions back as observations enables autoregressive rollouts. Only shared-origin forecasting is evaluated; the other setups illustrate request-token flexibility.

\paragraph{Limitations.}
As a Transformer-based method, \model{} has an attention cost that grows quadratically with sequence length and can become a bottleneck for very long sequences. This was not a major constraint here: the relatively short observation histories (Table~\ref{tab:dataset-summary}) and batch sizes (Table~\ref{tab:architectures}) kept computation manageable on a single 24\,GB GPU.

\model{} is trained separately for each dataset and task, with dataset-specific channel embeddings; zero-shot transfer to new datasets or previously unseen channels is not evaluated. Although forecasting produces distributions over value bins, our evaluation focuses on forecast accuracy rather than uncertainty quality: calibration and prediction-interval coverage remain untested.

\section{Conclusion}
\label{sec:conclusion}
\model{} combines observation tokens and joint SSL in a decoder-only Transformer for forecasting and classification, using request tokens to specify forecast channels, origins, and horizons. It achieves the lowest mean forecasting errors and competitive classification scores while training faster than the strongest baselines. Its short training time also makes ensembles practical, offering further accuracy gains at additional training cost. These results support a shared decoder-only backbone design as an efficient alternative to specialized irregular-time-series architectures. Regularly sampled time series can use the same tokenization, although this setting and rolling forecasts remain to be evaluated.

\subsubsection*{Broader Impact Statement}
\model{} is evaluated as a research method, not as a clinical decision system. Errors and biases in mortality or length-of-stay predictions could harm patients if used to guide care. Clinical deployment would require external validation, calibration, subgroup performance checks, and clinical oversight. Clinical data and trained models should be handled under appropriate access controls and dataset-use agreements to reduce privacy risks.

\section*{AI Use Statement}
We used generative AI tools to explore hypotheses, discuss related work, design experiments, and interpret results. They also assisted with mathematical derivations, implementing and debugging experimental and analysis code, and drafting and revising the manuscript and figure code.

The authors directed the research, assessed the scientific claims, and take full responsibility for the final text, code, and results.

\section*{Acknowledgments}
The authors thank the Fondation privée des HUG for the funding of the PhD research.

\FloatBarrier
\label{sec:main-end}
\clearpage
\bibliographystyle{tmlr}
\renewcommand{\bibfont}{\small}
\bibliography{references}
\clearpage
\appendix
\section{Aggregation and variability}
\label{app:aggregation}
\subsection{What does ``mean'' mean?}
\label{app:means}
The following conventions apply throughout the paper:
\begin{itemize}
\item \textbf{Arithmetic mean} is used across classification tasks for AUROC and normalized AUPRC, across datasets/tasks for inference latency, and over seeds, timing repetitions, and ensemble members.
\item \textbf{Geometric mean} is used across datasets/tasks for forecasting MSE and MAE, parameter counts, total training time, and time per epoch.
\end{itemize}
The geometric mean allows averaging values across different scales by reducing the influence of differences in magnitude compared to the arithmetic mean.

\subsection{Metric computation}
\label{app:metrics}

Forecasting MSE and MAE use the same postprocessing convention as the tPatchGNN protocol~\citep{zhangIrregularMultivariateTime2024}: predictions and targets are compared after channel-wise min--max scaling for MIMIC-III, P12, and Human Activity, while USHCN remains on its supplied scale. Metrics pool all observed target entries; targets are not clipped for evaluation.

Since AUPRC is sensitive to class prevalence (hence to the classification task), unlike AUROC, we use normalized AUPRC (nAUPRC) when averaging across classification tasks:
\begin{equation}
\mathrm{nAUPRC}=\frac{\mathrm{AUPRC}-\pi}{1-\pi}
\label{eq:normalized-auprc}
\end{equation}
where $\pi$ is the prevalence of the positive class. This min--max rescaling maps the prevalence reference $\pi$ to 0 and perfect ranking to 1. Individual task columns report ordinary AUPRC. Class counts appear in Table~\ref{tab:dataset-details}.

\section{Additional method details}
\label{app:implementation}
\subsection{Token embeddings, attention, and readout}
For a positive channel scale, values are standardized as $z=(v-\mu_c)/(\sigma_c+\varepsilon)$, with $\varepsilon=10^{-6}$. Constant or undefined scales use a unit input scale. Forecast decoding retains the raw channel standard deviation, including zero for constant channels. After clipping to $[-5,5]$, input values are mapped to $[0,1]$ as $(\operatorname{clip}(z,-5,5)+5)/10$. Times and horizons use $t/W$ and $h/W$, where $W$ spans the full forecasting window: 24 hours of history and a 24-hour horizon give $W=48$ hours. Classification uses its input-window duration. The Fourier frequencies $f_r$ in Equation~\ref{eq:fourier} are logarithmically spaced from $0.5$ to $256$ cycles over $[0,1]$.

Transformer blocks use root mean square layer normalization (RMSNorm; \citealp{zhangRootMeanSquare2019}) before attention and the Swish-based gated linear unit (SwiGLU; \citealp{shazeerGLUVariantsImprove2020}) feed-forward module. For each head of width $d_h$, LeRoPE rotates coordinate pair $r$ by $t\omega_r\exp(\beta_r)$ at time $t$, with $\omega_r=10000^{-2r/d_h}$ and $\beta_r$ initialized to zero. These positive frequency multipliers are shared across layers and heads.

Simultaneous observations are mutually visible. An interleaved request must follow exactly the observations available at $t_f$; its position and mask, not its forecast horizon, determine its causal information. This is the condition required for Figure~\ref{fig:recurrent-requests}.

\begin{figure}[!htbp]
    \centering
    \includegraphics[width=\linewidth]{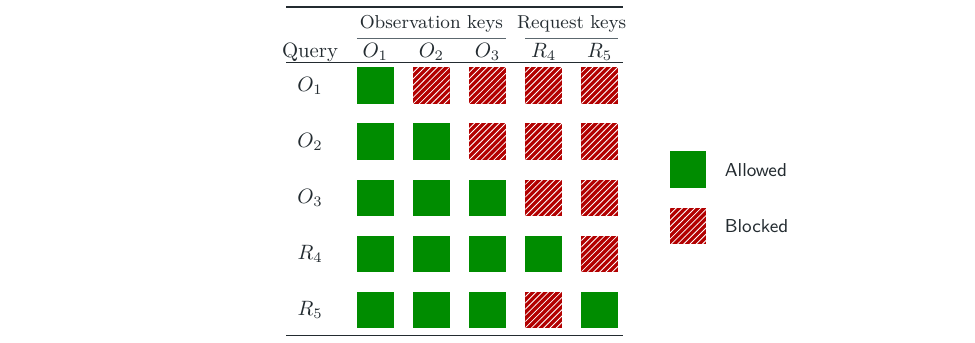}
    \caption{Forecasting attention mask for observation tokens $O_1,O_2,O_3$ and requests $R_4,R_5$ in Figure~\ref{fig:forecasting}, with $t_1<t_2<t_3<t_f$. Rows are queries and columns are keys; solid green squares allow attention and hatched red squares block it. Observation tokens are causal; requests read preceding observations and themselves, but not each other, so each prediction is unaffected by other requests. Simultaneous observations are mutually visible (not shown).}
    \label{fig:forecasting-mask}
\end{figure}

Figure~\ref{fig:forecasting-mask} illustrates the forecasting attention mask for the example in Figure~\ref{fig:forecasting}.

\subsection{Channel weights}
For channel $c$, let $F_c$ and $O_c$ count forecast targets and observation tokens in the training split. With masking rate $m$, the expected supervised count and its weight are
\begin{equation}
N_c=F_c+mO_c,
\qquad
w_c=\frac{\frac{1}{C}\sum_{k=1}^{C}N_k}{N_c}
\label{eq:channel-weights}
\end{equation}

For the supervision ablations, channel weights are always computed using the default masking rate in Equation~\ref{eq:channel-weights} and held fixed. Masking-only training sets $\lambda=0$ while retaining the default $m$, isolating reconstruction supervision. Setting $m=0$ as well then changes only input masking relative to masking-only training.

For classification, use $N_c=O_c$ in Equation~\ref{eq:channel-weights}, where $O_c$ counts continuous observations of channel $c$ in the training records' 48-hour inputs. The common masking probability cancels from the normalized weights. These weights apply only to reconstruction CE; binary record labels and static inputs do not enter the counts, and record BCE remains unweighted.

\section{Data and benchmark adaptations}
\label{app:data}

\subsection{Datasets and availability}
\label{app:datasets}
\paragraph{MIMIC-III.}
MIMIC-III~\citep{johnsonMIMICIIIFreelyAccessible2016} contains de-identified intensive care records, including vital signs and laboratory measurements. We use the 96-channel, 23,457-record tPatchGNN extract~\citep{yinMIMICIIIExtTPatchGNN2025}, available under credentialed access at \url{https://physionet.org/content/mimic-iii-ext-tpatchgnn/1.0.0/}. We generate \texttt{full\_dataset.csv} from credentialed MIMIC-III v1.4 data using the Neural Flows~\citep{bilos2021neuralflows} preprocessing code at \url{https://github.com/mbilos/neural-flows-experiments}. This pipeline merges clinical measurements by admission and timestamp, exports channel values with observation masks, and creates \texttt{complete\_death\_tags.csv} for mortality labels.

\paragraph{PhysioNet Challenge 2012 (P12).}
P12~\citep{silvaPredictingInHospitalMortality2012} contains 12,000 intensive care stays with 37 dynamic channels recorded during the first 48 hours. The PhysioNet challenge archive~\citep{silva2012dataset} provides measurements and outcomes at \url{https://physionet.org/content/challenge-2012/1.0.0/}. The released \texttt{Outcomes-*.txt} files provide in-hospital mortality and length of stay. The latter counts days from ICU admission until hospitalization ends, including time outside the ICU. We predict whether this duration exceeds three days, not whether more than three days remain after the input window.

\paragraph{USHCN.}
The United States Historical Climatology Network~\citep{menne2015long} provides long-term weather records from stations across the contiguous United States: \url{https://www.ncei.noaa.gov/products/land-based-station/us-historical-climatology-network}. We use the \texttt{small\_chunked\_sporadic.csv} extract from \url{https://github.com/usail-hkust/t-PatchGNN}, with five channels: snowfall, snow depth, precipitation, and maximum and minimum temperature.

\paragraph{Human Activity.}
The Localization Data for Person Activity dataset~\citep{localization_data_for_person_activity_196} records five people wearing tags on both ankles, the belt, and the chest. It is available from the University of California, Irvine (UCI) Machine Learning Repository at \url{https://archive.ics.uci.edu/dataset/196/localization}. The three spatial coordinates from each tag form 12 channels; we forecast these measurements rather than classify the supplied activity labels.

\paragraph{Clinical classification cohorts.}
All three classification tasks use the first 48 hours of available measurements, and mortality retains all records in the respective clinical cohorts. For P12 length of stay, we exclude 167 records with the missing/unknown value $-1$ and five records reporting a one-day stay. These 172 exclusions apply only to length of stay; remaining records retain their original split assignments. Table~\ref{tab:dataset-details} gives split sizes, positive counts, and prevalence; the high prevalence of stays exceeding three days makes raw AUPRC especially easy to misinterpret.
\begin{table}[t]
\centering
\caption{Dataset sizes after windowing or task-specific exclusions. (a) Forecasting windows. (b) Classification records with 48-hour inputs: Total counts all records, Pos. counts positive labels, and \% gives their prevalence within each split, rounded to one decimal. LOS denotes hospital length of stay measured from ICU admission.}
\label{tab:dataset-details}
\par\vspace{\baselineskip}
\setlength{\tabcolsep}{3pt}
\textbf{(a) Forecasting}\par\smallskip
\begin{tabular*}{\linewidth}{@{\extracolsep{\fill}}lrrrr@{}}
\toprule
Dataset & Channels & Train & Validation & Test \\
\midrule
MIMIC-III & 96 & 14,073 & 4,692 & 4,692\\
P12 & 37 & 7,200 & 2,400 & 2,400\\
USHCN & 5 & 15,715 & 5,224 & 5,259\\
Human Activity & 12 & 3,318 & 1,007 & 1,075\\
\bottomrule
\end{tabular*}

\medskip
\textbf{(b) Classification}\par\smallskip
\begin{tabular*}{\linewidth}{@{\extracolsep{\fill}}lr*{3}{rrr}@{}}
\toprule
& & \multicolumn{3}{c}{Train} & \multicolumn{3}{c}{Validation} & \multicolumn{3}{c}{Test} \\
\cmidrule(lr){3-5}\cmidrule(lr){6-8}\cmidrule(l){9-11}
Task & Channels & Total & Pos. & \% & Total & Pos. & \% & Total & Pos. & \% \\
\midrule
MIMIC-III mortality & 96 & 14,073 & 1,414 & 10.0 & 4,692 & 425 & 9.1 & 4,692 & 468 & 10.0\\
P12 mortality & 37 & 7,200 & 1,054 & 14.6 & 2,400 & 322 & 13.4 & 2,400 & 331 & 13.8\\
P12 LOS $>3$ days & 37 & 7,097 & 6,697 & 94.4 & 2,371 & 2,248 & 94.8 & 2,360 & 2,211 & 93.7\\
\bottomrule
\end{tabular*}
\end{table}

\subsection{Shared data and preprocessing}
Forecasting and classification share the same clinical source records, observations, and record-level splits, apart from the length-of-stay exclusions above. Both tasks reuse the same per-channel statistics, before task-specific exclusions; no test values are used. Within each task, \model{} and all baselines receive the same observed values, targets, and split assignments; model-specific input conversions are described below. Static covariates are excluded except in the dedicated ablations.

\subsection{Baseline implementations and comparison scope}
\label{app:baselines}
Baselines use \href{https://github.com/Ladbaby/PyOmniTS}{PyOmniTS}, except QuITE-based methods, which were unavailable there and use the \href{https://github.com/Meaningfull9502/QuITE}{official QuITE repository}. Forecasting retains all measured targets within a fixed-duration horizon rather than a fixed timestamp count. Target tensors are padded, with masks excluding padding and unmeasured entries from losses and metrics. Fixed-output heads match the maximum target-timestamp count, with patch padding if needed; native irregular heads receive target timestamps. These output-protocol adaptations modify only the output layer, leaving the rest of the architecture unchanged. Baselines retain their scripts' optimization settings, tuning, epoch caps, and validation-based early stopping rules.

The LOCF and SAITS variants of PatchTST and iTransformer use history-only gridding; SAITS fits training inputs only, and targets remain unchanged. Their QuITE variants do not impute missing values. Classification imputation is rebuilt for each task's 48-hour inputs. FourierGNN~\citep{yi2023fouriergnn} retains its observation-indexed zero filling and padding.

Classification uses existing or adapted record-level heads. Hi-Patch uses six eight-hour patches; Raindrop's head count is adjusted to its channel-dependent width. GRU-D corrections fix observation masks, causal carry-forward, and padding without changing its decay or recurrent parameterization. SeFT~\citep{horn2020set} uses corrected observation encoding, global context, and attention pooling; its forecasting head is a benchmark adaptation.

\FloatBarrier

\section{Hyperparameter selection and configurations}
\label{app:selection}
\subsection{Search and training setup}
\paragraph{Why use $\mu$P?}
Under maximal-update parameterization ($\mu$P), the scaling of initialization and optimization is chosen so that useful learning-rate behavior is more stable as width increases~\citep{yangTuningLargeNeural2021}. The same work also demonstrates transfer across depth for pre-normalization Transformers, although this evidence is empirical and does not extend to every hyperparameter. This motivates searching optimization on a cheap base model, then transferring those settings to wider and deeper candidates. We follow the official parameterization and check width stability of our implementation using coordinate checks in Appendix~\ref{app:mup-check}.

\paragraph{Search procedure.}
Both tasks use the same two-stage selection procedure. The first stage jointly tunes optimization and supervision on a fixed compact model over 80 trials. The second stage transfers these settings using $\mu$P and searches model scale over 40 trials. The final models are denoted \model{}; the compact base models are denoted \model{} (small), with their accuracy--size trade-off discussed in Section~\ref{sec:results-size}. Tables~\ref{tab:forecasting-results} and~\ref{tab:classification-results} show that \model{} (small) is already competitive on both tasks, with further gains from its ten-model ensemble, 10-\model{} (small). Table~\ref{tab:search-spaces} gives the search spaces; Tables~\ref{tab:optimization} and~\ref{tab:architectures} give the base and final configurations, respectively.

We use adaptive moment estimation with decoupled weight decay (AdamW), with $(\beta_1,\beta_2)=(0.9,0.999)$ and $\varepsilon=10^{-8}$~\citep{loshchilov2019adamw}, and study two learning-rate schedules: constant, or linear warmup followed by inverse-square-root decay.
\begin{table}[!htb]
\centering
\caption{Hyperparameter search spaces. Both tasks use an 80-trial small-model optimization search followed by a 40-trial scale search with the selected optimization and supervision settings fixed. Log-uniform ranges are continuous; braces give discrete choices. Reconstruction weight is zero when masking is zero.}
\label{tab:search-spaces}
\par\vspace{\baselineskip}
\begin{tabularx}{\linewidth}{@{}lX@{}}
\toprule
Parameter & Search space\\
\midrule
\multicolumn{2}{l}{Small-model optimization}\\
Learning rate $\eta$ & Log-uniform $[10^{-5},10^{-1}]$\\
Weight decay & Log-uniform $[\eta /1000,1000 \eta]$\\
Schedule & Constant or warmup followed by inverse-square-root decay\\
Warmup duration & Log-uniform $[0.05,10]$ epochs\\
Masking rate $m$ & $\{0,0.05,0.10,0.15,0.20,0.25,0.30,0.35,0.40\}$\\
Reconstruction weight $\lambda$ & Zero or log-uniform $[0.001,8]$\\
\midrule
\multicolumn{2}{l}{Big-model optimization}\\
Width & $\{32,64,128,256,512\}$\\
Layers & $\{2,4,8,16\}$\\
Attention heads & $\{1,2,4,8,16\}$\\
Batch size & $\{64,128,256,512\}$\\
Forecast vocabulary size & $\{50,100,250,500,1000,1500,2000,5000\}$\\
Classification vocabulary size & Fixed at 500 bins\\
\bottomrule
\end{tabularx}
\end{table}

\begin{table}[!htb]
\centering
\caption{Selected \model{} (small) configurations. All tasks use base model with width 32, 2 layers, 2 heads, 500 bins, and batch size 64. Warmup is in epochs; a dash indicates a constant learning rate.}
\label{tab:optimization}
\par\vspace{\baselineskip}
\setlength{\tabcolsep}{4pt}
\begin{tabular}{@{}lccccc@{}}
\toprule
Dataset/task & Learning rate & Weight decay & Warmup & Masking & $\lambda$\\
\midrule
\multicolumn{6}{l}{Forecasting}\\
MIMIC-III & $2.04\times10^{-2}$ & $1.27\times10^{-4}$ & 4.3 & 0.10 & 0.013\\
P12 & $2.19\times10^{-2}$ & $6.37\times10^{-3}$ & 9.8 & 0.40 & 0.64\\
USHCN & $5.29\times10^{-3}$ & $2.46\times10^{-4}$ & 2.5 & 0.30 & 0.75\\
Human Activity & $5.77\times10^{-3}$ & $3.80\times10^{-5}$ & 9.0 & 0.25 & 0.75\\
\midrule
\multicolumn{6}{l}{Classification}\\
MIMIC-III mortality & $7.12\times10^{-3}$ & $4.94\times10^{-5}$ & --- & 0.20 & 0.93\\
P12 mortality & $4.21\times10^{-2}$ & $1.23\times10^{-3}$ & 1.1 & 0.20 & 0.57\\
P12 LOS $>3$ days & $9.49\times10^{-3}$ & $3.35\times10^{-4}$ & --- & 0.10 & 0.56\\
\bottomrule
\end{tabular}
\end{table}

\begin{table}[!htb]
\centering
\caption{Selected \model{} configurations. Optimization and supervision settings are shared with the corresponding small models in Table~\ref{tab:optimization}.}
\label{tab:architectures}
\par\vspace{\baselineskip}
\begin{tabular}{@{}lccccc@{}}
\toprule
Configuration & Width & Layers & Heads & Bins & Batch size\\
\midrule
\multicolumn{6}{l}{Forecasting}\\
MIMIC-III & 512 & 4 & 8 & 50 & 128\\
P12 & 512 & 4 & 8 & 50 & 128\\
USHCN & 128 & 16 & 4 & 250 & 64\\
Human Activity & 256 & 8 & 8 & 50 & 64\\
\midrule
\multicolumn{6}{l}{Classification}\\
MIMIC-III mortality & 128 & 8 & 2 & 500 & 64\\
P12 mortality & 64 & 2 & 2 & 500 & 64\\
P12 LOS $>3$ days & 64 & 8 & 4 & 500 & 64\\
\bottomrule
\end{tabular}
\end{table}

\subsection{Implementation and coordinate check for \texorpdfstring{$\mu$P}{muP}}
\label{app:mup-check}
\paragraph{Implementation.}
We reproduce the scaling rules of the \href{https://github.com/microsoft/mup}{official implementation} with reference width $D_0=32$. Learned embeddings have zero-mean Gaussian initialization with unit standard deviation; query projections and output heads are initialized to zero. Other hidden linear weights use fan-in-scaled Gaussian initialization, with gain $\sqrt{2}$ for the feed-forward output projection. Attention scores are scaled by $\sqrt{D_0}/d_h$ instead of $1/\sqrt{d_h}$, where $d_h$ is the head width. Output logits are divided by $D/D_0$, for both the forecasting head and the two classification heads.

For hidden weight matrices, AdamW learning rates are divided by the fan-in width ratio relative to the base model, and weight decay is multiplied by the same ratio. The feed-forward output projection uses its own hidden-width ratio. Embeddings, normalization scales, and output heads retain the base learning rate. Schedulers preserve these per-group learning-rate ratios.

\begin{figure}[!htbp]
    \centering
    \includegraphics[width=\linewidth,height=0.75\textheight,keepaspectratio]{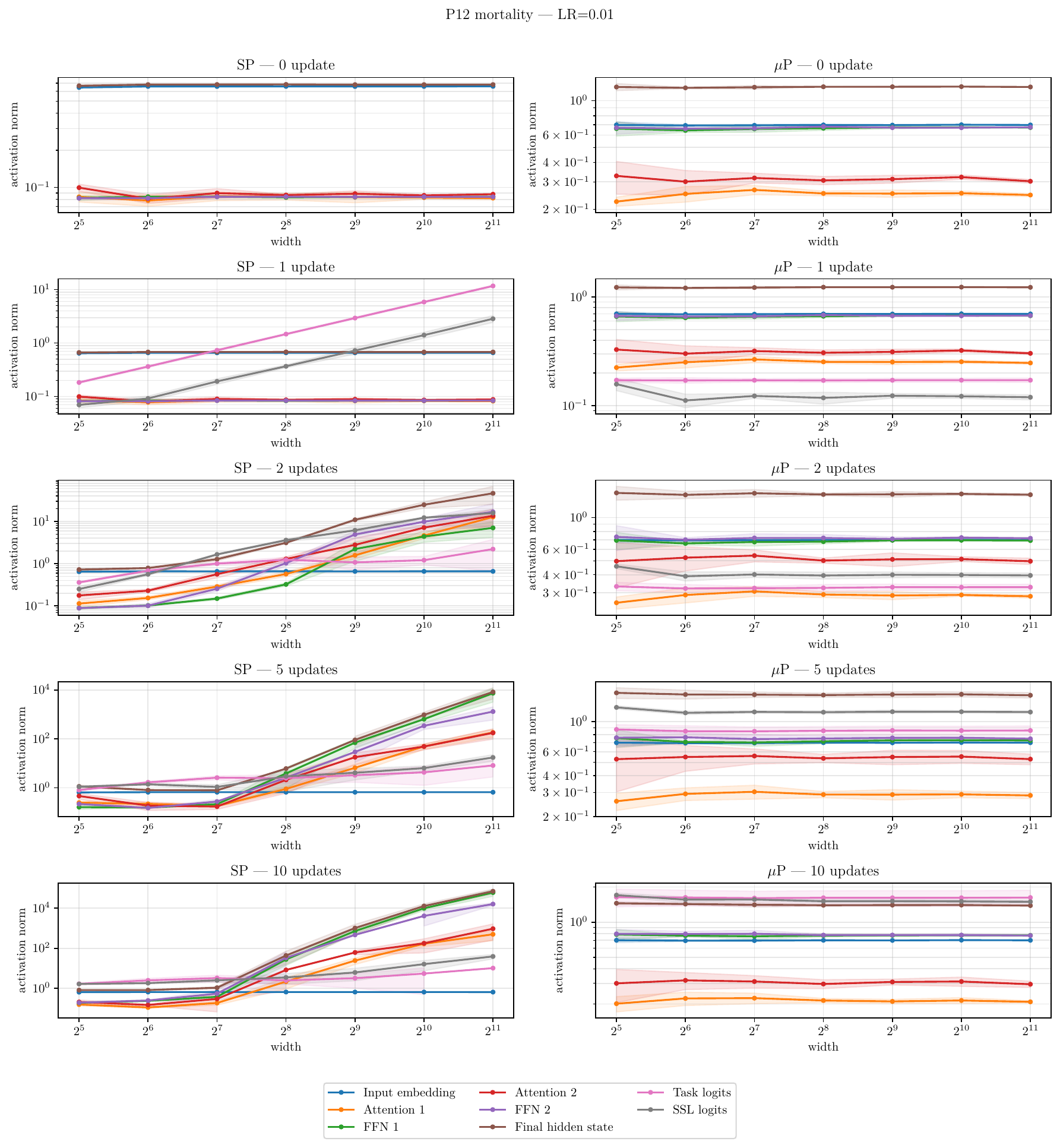}
    \caption{P12 mortality classification coordinate check. Columns compare SP and $\mu$P; rows show activations after 0, 1, 2, 5, and 10 updates. Each update is one AdamW optimization step on the same fixed training minibatch. Activation norm denotes mean absolute coordinate magnitude. Lines average five seeds; shading shows $\pm$ one sample std. Task logits are classification outputs; SSL logits are auxiliary value predictions.}
    \label{fig:mup-classification}
\end{figure}

\paragraph{Coordinate check.}
Figure~\ref{fig:mup-classification} compares standard parameterization (SP) and $\mu$P on P12 mortality classification. Here, $\mu$P keeps activation magnitudes approximately stable as width increases, while SP develops large hidden activations at high widths. This short, training-only check varies width at fixed depth and supports width stability under the tested settings.

\FloatBarrier

\section{Static-feature ablations}
\label{app:static}
\model{} supports several ways to incorporate static features; we investigate five of them here. Integrating static and time-series inputs has also been studied in clinical recurrent models~\citep{li2021staticdynamic}. Only P12 includes static features in our benchmark: age, gender, height, and intensive care unit (ICU) type. We add them to \model{} and retain its selected architecture and optimization settings. These experiments change the available inputs and are therefore separate from the no-static baseline comparisons. Late fusion follows established feature-fusion practice~\citep{tipirneniSelfSupervisedTransformerSparse2022}. Each table reports five runs per configuration, with the no-static control taken from the main results.

Continuous static values use Fourier features and categorical static values use learned embeddings. These feature vectors are concatenated into a record-level static vector $s$. Let $x_i$ denote a dynamic token embedding and $\concat$ feature concatenation. The five alternatives in Tables~\ref{tab:forecasting-static} and~\ref{tab:classification-static} are defined as follows:
\begin{itemize}
\item \textbf{Half-token concatenation:} each input token is $s\concat x_i\in\mathbb{R}^{D}$, with $s,x_i\in\mathbb{R}^{D/2}$. Dynamic blocks share half the width, and the same static vector fills the other half.
\item \textbf{Full-width addition:} each input token is $s+x_i$, with $s,x_i\in\mathbb{R}^{D}$. Addition takes place before attention.
\item \textbf{Static prefix:} the input sequence becomes $(s,x_1,\ldots,x_L)$, with $s\in\mathbb{R}^{D}$ and $L$ the original sequence length. This extra token has rotary timestamp zero, no reconstruction target, and is excluded from classification pooling. In forecasting, it is visible to all tokens but cannot read later observations.
\item \textbf{Adaptive normalization:} inspired by adaptive layer normalization (AdaLN; \citealp{peebles2023dit}), we condition RMSNorm on $s\in\mathbb{R}^{D}$:
\[
\widetilde x=(1+\gamma(s))\odot\operatorname{RMSNorm}(x)+\beta(s)
\]
Here $x$ is a hidden state, $\odot$ denotes elementwise multiplication, and the learned maps $\gamma$ and $\beta$ produce width-$D$ vectors after each RMSNorm. They are initialized to zero, so the modulation initially leaves normalized features unchanged.
\item \textbf{Late fusion:} a learned linear projection reduces the final normalized token state $h_i\in\mathbb{R}^{D}$ to $Wh_i\in\mathbb{R}^{D/2}$. The forecasting head receives $Wh_i\concat s\in\mathbb{R}^{D}$, with $s\in\mathbb{R}^{D/2}$. For classification, each normalized channel-pooled vector $g_c$ becomes $Wg_c\concat s$ before flattening, giving $CD$ classifier inputs. The reconstruction head receives $Wh_i\concat s$ using the same projection. Related late-fusion work concatenates physiological time-series encodings with clinical-note embeddings before prediction~\citep{shukla2020latefusion}.
\end{itemize}

\paragraph{Forecasting.}
In Table~\ref{tab:forecasting-static}, the static prefix has the lowest test MSE and MAE, 0.71\% and 0.33\% below the no-static control. Half-token concatenation has 0.45\% lower MSE but nearly unchanged MAE. Adaptive normalization and projected late fusion do not improve either metric. These modest differences do not establish a significant advantage for one integration method.
\begin{table}[!htb]
\centering
\caption{P12 forecasting static-feature ablations (lower is better): test mean $\pm$ std over 5 seeds. All variants use \model{} with fixed backbone architectures and optimization settings. Multiply both means and stds by their header scale. Params and Time report the parameter count and mean total training time for this single task. \textbf{Bold}/\underline{underline} mark the best/second-best metrics. The static prefix has the lowest MSE and MAE.}
\label{tab:forecasting-static}
\par\vspace{\baselineskip}
\footnotesize
\setlength{\tabcolsep}{2pt}
\begin{tabular}{@{}lrrrr@{}}
\toprule
 & \multicolumn{2}{c}{P12 forecasting} & \multicolumn{2}{c}{Resources} \\
\cmidrule(lr){2-3}\cmidrule(lr){4-5}
Static features & \multicolumn{1}{c}{\shortstack{MSE\\$10^{-3}$}} & \multicolumn{1}{c}{\shortstack{MAE\\$10^{-2}$}} & \multicolumn{1}{c}{\shortstack{Params\\\strut}} & \multicolumn{1}{c}{\shortstack{Time\\(min)}} \\
\midrule
No static input (default) & \tablenumber{9}{.999}{\tableplain}{3}{.588}\textsubscript{\tiny \ensuremath{\pm}\tablenumber{9}{.999}{\tableplain}{0}{.023}} & \tablenumber{9}{.999}{\tableunderline}{3}{.158}\textsubscript{\tiny \ensuremath{\pm}\tablenumber{9}{.999}{\tableplain}{0}{.007}} & \tablecompact{99.9M}{\tableplain}{12.6M} & \tablenumber{99}{.99}{\tableplain}{5}{.15} \\
Half-token concatenation & \tablenumber{9}{.999}{\tableunderline}{3}{.571}\textsubscript{\tiny \ensuremath{\pm}\tablenumber{9}{.999}{\tableplain}{0}{.046}} & \tablenumber{9}{.999}{\tableplain}{3}{.160}\textsubscript{\tiny \ensuremath{\pm}\tablenumber{9}{.999}{\tableplain}{0}{.019}} & \tablecompact{99.9M}{\tableplain}{12.6M} & \tablenumber{99}{.99}{\tableplain}{8}{.81} \\
Full-width addition & \tablenumber{9}{.999}{\tableplain}{3}{.607}\textsubscript{\tiny \ensuremath{\pm}\tablenumber{9}{.999}{\tableplain}{0}{.069}} & \tablenumber{9}{.999}{\tableplain}{3}{.197}\textsubscript{\tiny \ensuremath{\pm}\tablenumber{9}{.999}{\tableplain}{0}{.035}} & \tablecompact{99.9M}{\tableplain}{12.6M} & \tablenumber{99}{.99}{\tableplain}{9}{.16} \\
Static prefix & \tablenumber{9}{.999}{\tablebold}{3}{.562}\textsubscript{\tiny \ensuremath{\pm}\tablenumber{9}{.999}{\tableplain}{0}{.033}} & \tablenumber{9}{.999}{\tablebold}{3}{.148}\textsubscript{\tiny \ensuremath{\pm}\tablenumber{9}{.999}{\tableplain}{0}{.009}} & \tablecompact{99.9M}{\tableplain}{12.6M} & \tablenumber{99}{.99}{\tableplain}{10}{.46} \\
Adaptive normalization & \tablenumber{9}{.999}{\tableplain}{3}{.685}\textsubscript{\tiny \ensuremath{\pm}\tablenumber{9}{.999}{\tableplain}{0}{.054}} & \tablenumber{9}{.999}{\tableplain}{3}{.186}\textsubscript{\tiny \ensuremath{\pm}\tablenumber{9}{.999}{\tableplain}{0}{.013}} & \tablecompact{99.9M}{\tableplain}{17.3M} & \tablenumber{99}{.99}{\tableplain}{6}{.55} \\
Late fusion & \tablenumber{9}{.999}{\tableplain}{3}{.593}\textsubscript{\tiny \ensuremath{\pm}\tablenumber{9}{.999}{\tableplain}{0}{.017}} & \tablenumber{9}{.999}{\tableplain}{3}{.180}\textsubscript{\tiny \ensuremath{\pm}\tablenumber{9}{.999}{\tableplain}{0}{.008}} & \tablecompact{99.9M}{\tableplain}{12.7M} & \tablenumber{99}{.99}{\tableplain}{6}{.70} \\
\bottomrule
\end{tabular}
\end{table}

\paragraph{Classification.}
In Table~\ref{tab:classification-static}, the static prefix has the highest mean AUROC and normalized AUPRC, only 0.02 and 0.15~pp above the no-static control. Full-width addition has the highest mortality AUROC, whereas the no-static control has the highest LOS AUROC. No integration method improves both tasks uniformly.
\begin{table}[!htb]
\centering
\caption{P12 classification static-feature ablations (higher is better): test mean $\pm$ std over 5 seeds. All variants use \model{} with fixed backbone architectures and optimization settings. Overall scores use arithmetic means across the two tasks, with AUPRC normalized by prevalence. Params and Time report geometric means of parameter counts and mean total training times across the two tasks. \textbf{Bold}/\underline{underline} mark the best/second-best metrics. The static prefix has the highest mean AUROC and nAUPRC.}
\label{tab:classification-static}
\par\vspace{\baselineskip}
\footnotesize
\resizebox{\linewidth}{!}{%
\setlength{\tabcolsep}{2pt}
\begin{tabular}{@{}lrrrrrrrr@{}}
\toprule
 & \multicolumn{2}{c}{\shortstack{P12\\mortality}} & \multicolumn{2}{c}{\shortstack{P12\\LOS $>3$d}} & \multicolumn{2}{c}{Overall mean} & \multicolumn{2}{c}{Resources} \\
\cmidrule(lr){2-3}\cmidrule(lr){4-5}\cmidrule(lr){6-7}\cmidrule(lr){8-9}
Static features & \multicolumn{1}{c}{\shortstack{AUROC\\\strut}} & \multicolumn{1}{c}{\shortstack{AUPRC\\\strut}} & \multicolumn{1}{c}{\shortstack{AUROC\\\strut}} & \multicolumn{1}{c}{\shortstack{AUPRC\\\strut}} & \multicolumn{1}{c}{\shortstack{AUROC\\\strut}} & \multicolumn{1}{c}{\shortstack{nAUPRC\\\strut}} & \multicolumn{1}{c}{\shortstack{Params\\\strut}} & \multicolumn{1}{c}{\shortstack{Time\\(min)}} \\
\midrule
No static input (default) & \tablenumber{9}{.9999}{\tableplain}{0}{.8596}\textsubscript{\tiny \ensuremath{\pm}\tablenumber{9}{.999}{\tableplain}{0}{.006}} & \tablenumber{9}{.9999}{\tableplain}{0}{.5348}\textsubscript{\tiny \ensuremath{\pm}\tablenumber{9}{.999}{\tableplain}{0}{.019}} & \tablenumber{9}{.9999}{\tablebold}{0}{.8309}\textsubscript{\tiny \ensuremath{\pm}\tablenumber{9}{.999}{\tableplain}{0}{.009}} & \tablenumber{9}{.9999}{\tablebold}{0}{.9858}\textsubscript{\tiny \ensuremath{\pm}\tablenumber{9}{.999}{\tableplain}{0}{.001}} & \tablenumber{9}{.9999}{\tableunderline}{0}{.8453}\textsubscript{\tiny \ensuremath{\pm}\tablenumber{9}{.999}{\tableplain}{0}{.007}} & \tablenumber{9}{.9999}{\tableunderline}{0}{.6175}\textsubscript{\tiny \ensuremath{\pm}\tablenumber{9}{.999}{\tableplain}{0}{.020}} & \tablecompact{999M}{\tableplain}{201k} & \tablenumber{9}{.99}{\tableplain}{1}{.52} \\
Half-token concatenation & \tablenumber{9}{.9999}{\tableunderline}{0}{.8637}\textsubscript{\tiny \ensuremath{\pm}\tablenumber{9}{.999}{\tableplain}{0}{.005}} & \tablenumber{9}{.9999}{\tableunderline}{0}{.5385}\textsubscript{\tiny \ensuremath{\pm}\tablenumber{9}{.999}{\tableplain}{0}{.024}} & \tablenumber{9}{.9999}{\tableplain}{0}{.8266}\textsubscript{\tiny \ensuremath{\pm}\tablenumber{9}{.999}{\tableplain}{0}{.016}} & \tablenumber{9}{.9999}{\tableplain}{0}{.9851}\textsubscript{\tiny \ensuremath{\pm}\tablenumber{9}{.999}{\tableplain}{0}{.001}} & \tablenumber{9}{.9999}{\tableplain}{0}{.8451}\textsubscript{\tiny \ensuremath{\pm}\tablenumber{9}{.999}{\tableplain}{0}{.008}} & \tablenumber{9}{.9999}{\tableplain}{0}{.6144}\textsubscript{\tiny \ensuremath{\pm}\tablenumber{9}{.999}{\tableplain}{0}{.008}} & \tablecompact{999M}{\tableplain}{200k} & \tablenumber{9}{.99}{\tableplain}{1}{.67} \\
Full-width addition & \tablenumber{9}{.9999}{\tablebold}{0}{.8639}\textsubscript{\tiny \ensuremath{\pm}\tablenumber{9}{.999}{\tableplain}{0}{.005}} & \tablenumber{9}{.9999}{\tablebold}{0}{.5427}\textsubscript{\tiny \ensuremath{\pm}\tablenumber{9}{.999}{\tableplain}{0}{.009}} & \tablenumber{9}{.9999}{\tableplain}{0}{.8190}\textsubscript{\tiny \ensuremath{\pm}\tablenumber{9}{.999}{\tableplain}{0}{.004}} & \tablenumber{9}{.9999}{\tableplain}{0}{.9845}\textsubscript{\tiny \ensuremath{\pm}\tablenumber{9}{.999}{\tableplain}{0}{.001}} & \tablenumber{9}{.9999}{\tableplain}{0}{.8415}\textsubscript{\tiny \ensuremath{\pm}\tablenumber{9}{.999}{\tableplain}{0}{.003}} & \tablenumber{9}{.9999}{\tableplain}{0}{.6120}\textsubscript{\tiny \ensuremath{\pm}\tablenumber{9}{.999}{\tableplain}{0}{.006}} & \tablecompact{999M}{\tableplain}{201k} & \tablenumber{9}{.99}{\tableplain}{1}{.58} \\
Static prefix & \tablenumber{9}{.9999}{\tableplain}{0}{.8624}\textsubscript{\tiny \ensuremath{\pm}\tablenumber{9}{.999}{\tableplain}{0}{.003}} & \tablenumber{9}{.9999}{\tableplain}{0}{.5382}\textsubscript{\tiny \ensuremath{\pm}\tablenumber{9}{.999}{\tableplain}{0}{.009}} & \tablenumber{9}{.9999}{\tableunderline}{0}{.8284}\textsubscript{\tiny \ensuremath{\pm}\tablenumber{9}{.999}{\tableplain}{0}{.008}} & \tablenumber{9}{.9999}{\tableunderline}{0}{.9857}\textsubscript{\tiny \ensuremath{\pm}\tablenumber{9}{.999}{\tableplain}{0}{.001}} & \tablenumber{9}{.9999}{\tablebold}{0}{.8454}\textsubscript{\tiny \ensuremath{\pm}\tablenumber{9}{.999}{\tableplain}{0}{.005}} & \tablenumber{9}{.9999}{\tablebold}{0}{.6190}\textsubscript{\tiny \ensuremath{\pm}\tablenumber{9}{.999}{\tableplain}{0}{.009}} & \tablecompact{999M}{\tableplain}{201k} & \tablenumber{9}{.99}{\tableplain}{1}{.69} \\
Adaptive normalization & \tablenumber{9}{.9999}{\tableplain}{0}{.8412}\textsubscript{\tiny \ensuremath{\pm}\tablenumber{9}{.999}{\tableplain}{0}{.024}} & \tablenumber{9}{.9999}{\tableplain}{0}{.4685}\textsubscript{\tiny \ensuremath{\pm}\tablenumber{9}{.999}{\tableplain}{0}{.067}} & \tablenumber{9}{.9999}{\tableplain}{0}{.8195}\textsubscript{\tiny \ensuremath{\pm}\tablenumber{9}{.999}{\tableplain}{0}{.008}} & \tablenumber{9}{.9999}{\tableplain}{0}{.9845}\textsubscript{\tiny \ensuremath{\pm}\tablenumber{9}{.999}{\tableplain}{0}{.001}} & \tablenumber{9}{.9999}{\tableplain}{0}{.8303}\textsubscript{\tiny \ensuremath{\pm}\tablenumber{9}{.999}{\tableplain}{0}{.011}} & \tablenumber{9}{.9999}{\tableplain}{0}{.5688}\textsubscript{\tiny \ensuremath{\pm}\tablenumber{9}{.999}{\tableplain}{0}{.036}} & \tablecompact{999M}{\tableplain}{278k} & \tablenumber{9}{.99}{\tableplain}{2}{.08} \\
Late fusion & \tablenumber{9}{.9999}{\tableplain}{0}{.8630}\textsubscript{\tiny \ensuremath{\pm}\tablenumber{9}{.999}{\tableplain}{0}{.006}} & \tablenumber{9}{.9999}{\tableplain}{0}{.5368}\textsubscript{\tiny \ensuremath{\pm}\tablenumber{9}{.999}{\tableplain}{0}{.010}} & \tablenumber{9}{.9999}{\tableplain}{0}{.8223}\textsubscript{\tiny \ensuremath{\pm}\tablenumber{9}{.999}{\tableplain}{0}{.010}} & \tablenumber{9}{.9999}{\tableplain}{0}{.9845}\textsubscript{\tiny \ensuremath{\pm}\tablenumber{9}{.999}{\tableplain}{0}{.001}} & \tablenumber{9}{.9999}{\tableplain}{0}{.8427}\textsubscript{\tiny \ensuremath{\pm}\tablenumber{9}{.999}{\tableplain}{0}{.006}} & \tablenumber{9}{.9999}{\tableplain}{0}{.6084}\textsubscript{\tiny \ensuremath{\pm}\tablenumber{9}{.999}{\tableplain}{0}{.012}} & \tablecompact{999M}{\tableplain}{203k} & \tablenumber{9}{.99}{\tableplain}{1}{.36} \\
\bottomrule
\end{tabular}
}
\end{table}

\FloatBarrier

\clearpage
\section{Computational cost}
\label{app:cost}
\subsection{Training resources}
\label{app:resources}
Tables~\ref{tab:forecasting-training} and~\ref{tab:classification-training} report training costs and active parameter counts by dataset/task and overall. Counts include learned imputers and \model{}'s classification reconstruction head. Reported wall time covers the training loop, validation, and any imputer fitting.

\begin{table}[!htb]
\centering
\caption{Forecasting training cost: mean total training-loop wall time and mean time per epoch over 5 seeds. Params are reported per dataset; overall columns give geometric means over datasets. SAITS fitting is included in totals and Params, but not epoch times. \textbf{Bold}/\underline{underline} mark the best/second-best values in each column; lower is better. $^{\dagger}$ marks ASTGI's MIMIC-III timings on an 80\,GB A100 because it exceeds the RTX 4090's 24\,GB memory, and its overall timings over the other three datasets only; these timings are excluded from ranking.}
\label{tab:forecasting-training}
\par\vspace{\baselineskip}
\footnotesize
\resizebox{\linewidth}{!}{%
\setlength{\tabcolsep}{2pt}
\begin{tabular}{@{}lccccccccccccccc@{}}
\toprule
 & \multicolumn{3}{c}{MIMIC-III} & \multicolumn{3}{c}{P12} & \multicolumn{3}{c}{USHCN} & \multicolumn{3}{c}{Activity} & \multicolumn{3}{c}{Geometric mean} \\
\cmidrule(lr){2-4}\cmidrule(lr){5-7}\cmidrule(lr){8-10}\cmidrule(lr){11-13}\cmidrule(lr){14-16}
Method & \multicolumn{1}{c}{\shortstack{Total\\(min)}} & \multicolumn{1}{c}{\shortstack{Epoch\\(s)}} & \multicolumn{1}{c}{\shortstack{Params\\\strut}} & \multicolumn{1}{c}{\shortstack{Total\\(min)}} & \multicolumn{1}{c}{\shortstack{Epoch\\(s)}} & \multicolumn{1}{c}{\shortstack{Params\\\strut}} & \multicolumn{1}{c}{\shortstack{Total\\(min)}} & \multicolumn{1}{c}{\shortstack{Epoch\\(s)}} & \multicolumn{1}{c}{\shortstack{Params\\\strut}} & \multicolumn{1}{c}{\shortstack{Total\\(min)}} & \multicolumn{1}{c}{\shortstack{Epoch\\(s)}} & \multicolumn{1}{c}{\shortstack{Params\\\strut}} & \multicolumn{1}{c}{\shortstack{Total\\(min)}} & \multicolumn{1}{c}{\shortstack{Epoch\\(s)}} & \multicolumn{1}{c}{\shortstack{Params\\\strut}} \\
\midrule
\addlinespace[2pt]
\multicolumn{16}{@{}l}{\emph{Regular-input Transformers}} \\
iTransformer + LOCF & \tablenumber{9,999}{.99}{\tablebold}{3}{.20}\phantom{$^{\dagger}$} & \tablenumber{99,999}{.99}{\tableunderline}{9}{.18}\phantom{$^{\dagger}$} & \tablecompact{99.9M}{\tableplain}{591k} & \tablenumber{999}{.99}{\tablebold}{0}{.94} & \tablenumber{999}{.99}{\tableunderline}{3}{.46} & \tablecompact{99.9M}{\tableplain}{1.20M} & \tablenumber{999}{.99}{\tableplain}{4}{.81} & \tablenumber{9,999}{.99}{\tableplain}{9}{.77} & \tablecompact{99.9M}{\tableplain}{6.34M} & \tablenumber{99}{.99}{\tablebold}{0}{.48} & \tablenumber{99}{.99}{\tableunderline}{1}{.73} & \tablecompact{99.9M}{\tableplain}{6.34M} & \tablenumber{999}{.99}{\tablebold}{1}{.63}\phantom{$^{\dagger}$} & \tablenumber{999}{.99}{\tableunderline}{4}{.81}\phantom{$^{\dagger}$} & \tablecompact{99.9M}{\tableplain}{2.31M} \\
\bottomrule
\end{tabular}
}
\end{table}

\begin{table}[!htb]
\centering
\caption{Classification training cost: mean total training-loop wall time and mean time per epoch over 5 seeds. Params are reported per task; overall columns give geometric means over tasks. SAITS fitting is included in totals and Params, but not epoch times. \textbf{Bold}/\underline{underline} mark the best/second-best values in each column; lower is better.}
\label{tab:classification-training}
\par\vspace{\baselineskip}
\footnotesize
\resizebox{\linewidth}{!}{%
\setlength{\tabcolsep}{2pt}
\begin{tabular}{@{}lcccccccccccc@{}}
\toprule
 & \multicolumn{3}{c}{\shortstack{MIMIC-III\\mortality}} & \multicolumn{3}{c}{\shortstack{P12\\mortality}} & \multicolumn{3}{c}{\shortstack{P12\\LOS $>3$d}} & \multicolumn{3}{c}{Geometric mean} \\
\cmidrule(lr){2-4}\cmidrule(lr){5-7}\cmidrule(lr){8-10}\cmidrule(lr){11-13}
Method & \multicolumn{1}{c}{\shortstack{Total\\(min)}} & \multicolumn{1}{c}{\shortstack{Epoch\\(s)}} & \multicolumn{1}{c}{\shortstack{Params\\\strut}} & \multicolumn{1}{c}{\shortstack{Total\\(min)}} & \multicolumn{1}{c}{\shortstack{Epoch\\(s)}} & \multicolumn{1}{c}{\shortstack{Params\\\strut}} & \multicolumn{1}{c}{\shortstack{Total\\(min)}} & \multicolumn{1}{c}{\shortstack{Epoch\\(s)}} & \multicolumn{1}{c}{\shortstack{Params\\\strut}} & \multicolumn{1}{c}{\shortstack{Total\\(min)}} & \multicolumn{1}{c}{\shortstack{Epoch\\(s)}} & \multicolumn{1}{c}{\shortstack{Params\\\strut}} \\
\midrule
\addlinespace[2pt]
\multicolumn{13}{@{}l}{\emph{Regular-input Transformers}} \\
iTransformer + LOCF & \tablenumber{999}{.99}{\tablebold}{1}{.35} & \tablenumber{9,999}{.99}{\tablebold}{5}{.00} & \tablecompact{99.9M}{\tableplain}{578k} & \tablenumber{99}{.99}{\tablebold}{0}{.56} & \tablenumber{99}{.99}{\tableunderline}{2}{.71} & \tablecompact{99.9M}{\tableplain}{1.20M} & \tablenumber{99}{.99}{\tablebold}{0}{.61} & \tablenumber{99}{.99}{\tableunderline}{2}{.63} & \tablecompact{99.9M}{\tableplain}{1.20M} & \tablenumber{99}{.99}{\tablebold}{0}{.77} & \tablenumber{999}{.99}{\tableunderline}{3}{.29} & \tablecompact{99.9M}{\tableplain}{942k} \\
\bottomrule
\end{tabular}
}
\end{table}

\newpage
\subsection{Matched inference benchmark}
\label{app:inference}
\paragraph{Workload and timing boundary.}
We time five selected checkpoints per model at batch sizes $B\in\{1,16,64\}$. All methods, sizes, and seeds share 1,024 test records per dataset/task, sampled without replacement and batched consecutively in identical order, without sorting or truncation. Timing covers normalization, masks, LOCF/SAITS where used, model execution, and decoding from raw-valued GPU inputs to original-unit forecasts or classification probabilities. Disk access, CPU collation/gridding, transfers, loading, compilation, losses, and metrics are excluded; \model{}'s classification SSL head is skipped. This measures warmed resident prediction, not end-to-end latency or architecture-only cost.

\paragraph{Timing and aggregation.}
Runs use an otherwise idle 24\,GB RTX 4090 and 16 CPU threads. All models run in evaluation mode with 32-bit floating-point (FP32) parameters and inputs. Tables~\ref{tab:forecasting-inference} and~\ref{tab:classification-inference} report mean milliseconds per batch and sample std across five checkpoints. Overall values average datasets/tasks within replicate slots before computing their mean and std, as in Appendix~\ref{app:means}.

\paragraph{Memory failures.}
All \model{} measurements succeed. Baseline out-of-memory (OOM) failures occur during inference, before latency measurement, and affect all five seeds of each failed configuration. An overall entry is also marked OOM if any constituent dataset/task fails.
\begin{sidewaystable}[p]
\centering
\begingroup
\centering
\caption{Forecasting warmed resident prediction latency (ms per batch): mean $\pm$ std over five checkpoints on an RTX 4090 (FP32). $B$ is batch size; overall columns use arithmetic means across datasets. OOM marks memory failures during inference, including overall entries with any failed dataset. \textbf{Bold}/\underline{underline} mark the best/second-best means; lower is better. Protocol: Appendix~\ref{app:inference}.}
\label{tab:forecasting-inference}
\par\vspace{\baselineskip}
\fontsize{5}{5.7}\selectfont
\renewcommand{\tiny}{\fontsize{3.13}{3.6}\selectfont}
\setlength{\tabcolsep}{1pt}
\begin{tabular*}{\linewidth}{@{\extracolsep{\fill}}lrrrrrrrrrrrrrrr@{}}
\toprule
 & \multicolumn{3}{c}{MIMIC-III} & \multicolumn{3}{c}{P12} & \multicolumn{3}{c}{USHCN} & \multicolumn{3}{c}{Activity} & \multicolumn{3}{c}{\shortstack{Arithmetic\\mean}} \\
\cmidrule(lr){2-4}\cmidrule(lr){5-7}\cmidrule(lr){8-10}\cmidrule(lr){11-13}\cmidrule(lr){14-16}
Method & \multicolumn{1}{c}{$B=1$} & \multicolumn{1}{c}{$B=16$} & \multicolumn{1}{c}{$B=64$} & \multicolumn{1}{c}{$B=1$} & \multicolumn{1}{c}{$B=16$} & \multicolumn{1}{c}{$B=64$} & \multicolumn{1}{c}{$B=1$} & \multicolumn{1}{c}{$B=16$} & \multicolumn{1}{c}{$B=64$} & \multicolumn{1}{c}{$B=1$} & \multicolumn{1}{c}{$B=16$} & \multicolumn{1}{c}{$B=64$} & \multicolumn{1}{c}{$B=1$} & \multicolumn{1}{c}{$B=16$} & \multicolumn{1}{c}{$B=64$} \\
\midrule
\addlinespace[1pt]
\multicolumn{16}{@{}l}{\emph{Regular-input Transformers}} \\
\bottomrule
\end{tabular*}
\par\endgroup

\end{sidewaystable}
\begin{sidewaystable}[p]
\centering
\begingroup
\centering
\caption{Classification warmed resident prediction latency (ms per batch): mean $\pm$ std over five checkpoints on an RTX 4090 (FP32). Overall columns use arithmetic means across tasks. Hardware, notation, and highlighting follow Table~\ref{tab:forecasting-inference}.}
\label{tab:classification-inference}
\par\vspace{\baselineskip}
\fontsize{6.5}{7.1}\selectfont
\renewcommand{\tiny}{\fontsize{4.06}{4.5}\selectfont}
\setlength{\tabcolsep}{2pt}
\begin{tabular*}{\linewidth}{@{\extracolsep{\fill}}lrrrrrrrrrrrr@{}}
\toprule
 & \multicolumn{3}{c}{\shortstack{MIMIC-III\\mortality}} & \multicolumn{3}{c}{\shortstack{P12\\mortality}} & \multicolumn{3}{c}{\shortstack{P12\\LOS $>3$d}} & \multicolumn{3}{c}{\shortstack{Arithmetic\\mean}} \\
\cmidrule(lr){2-4}\cmidrule(lr){5-7}\cmidrule(lr){8-10}\cmidrule(lr){11-13}
Method & \multicolumn{1}{c}{$B=1$} & \multicolumn{1}{c}{$B=16$} & \multicolumn{1}{c}{$B=64$} & \multicolumn{1}{c}{$B=1$} & \multicolumn{1}{c}{$B=16$} & \multicolumn{1}{c}{$B=64$} & \multicolumn{1}{c}{$B=1$} & \multicolumn{1}{c}{$B=16$} & \multicolumn{1}{c}{$B=64$} & \multicolumn{1}{c}{$B=1$} & \multicolumn{1}{c}{$B=16$} & \multicolumn{1}{c}{$B=64$} \\
\midrule
\addlinespace[1pt]
\multicolumn{13}{@{}l}{\emph{Regular-input Transformers}} \\
\bottomrule
\end{tabular*}
\par\endgroup

\end{sidewaystable}
\FloatBarrier

\section{Effect of ensemble size}
\label{app:ensemble-size}
We vary ensemble size to analyze the accuracy--compute trade-off within \model{}: each additional member requires its own training and inference. Each dataset/task and model size has five independent groups of 100 members. Members follow the same selected configurations and training/evaluation protocol as the individual models in Tables~\ref{tab:forecasting-results} and~\ref{tab:classification-results}. Forecasting ensembles average decoded values; classification ensembles average probabilities. Curves show means and shaded sample stds over the five groups.
Numerical comparisons below use the references in these tables; the curves' one-member points instead use the first member of each ensemble group.
\subsection{Forecasting}
\begin{figure}[!htbp]
    \centering
    \includegraphics[width=\linewidth]{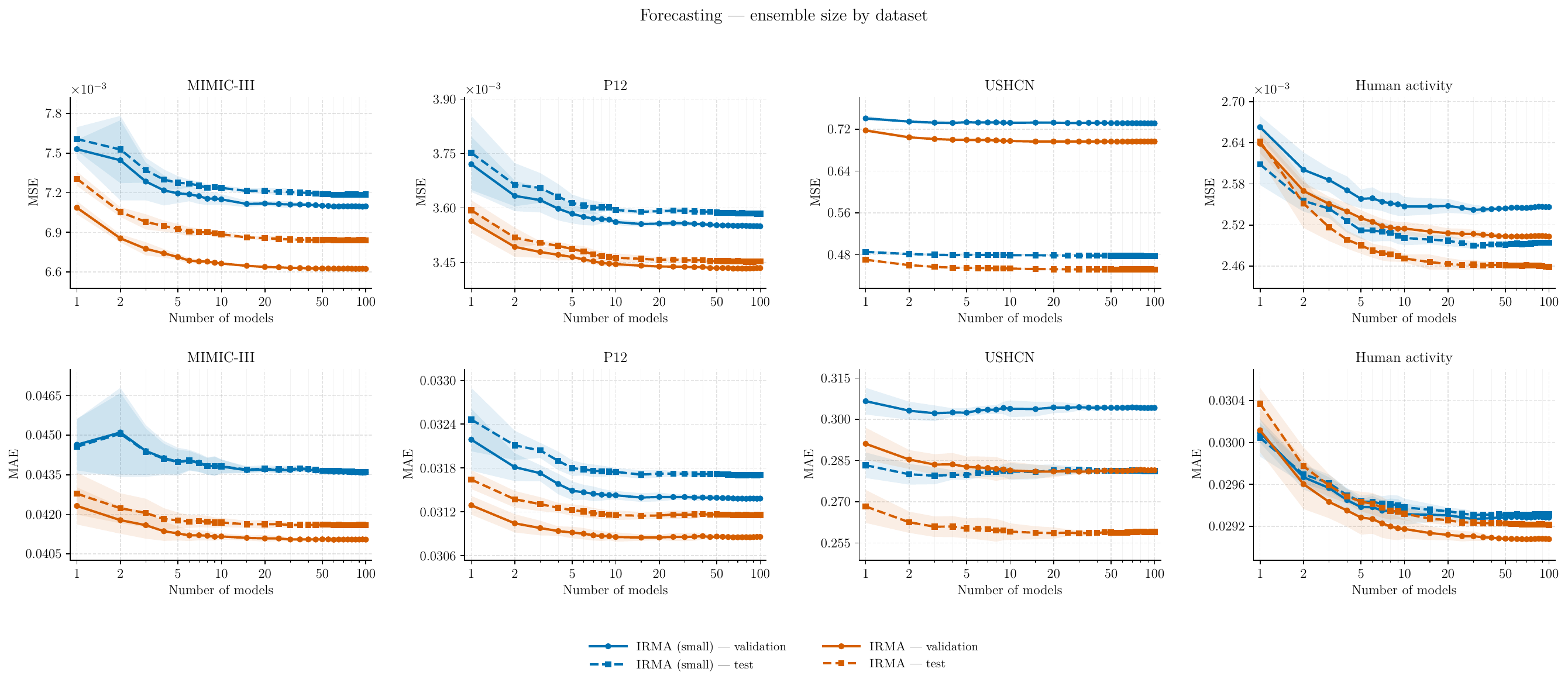}
    \caption{Forecasting errors against ensemble size for each dataset, using the selected \model{} (small) and \model{} configurations with up to 100 members. Top: MSE; bottom: MAE. Blue and orange identify \model{} (small) and \model{}; solid circles and dashed squares indicate validation and test, respectively. Curves average five independent ensemble seeds; shading shows $\pm$ one sample std. Each ensemble averages its members' decoded forecast values.}
    \label{fig:ensemble-forecasting-datasets}
\end{figure}

\begin{figure}[!htbp]
    \centering
    \includegraphics[width=\linewidth]{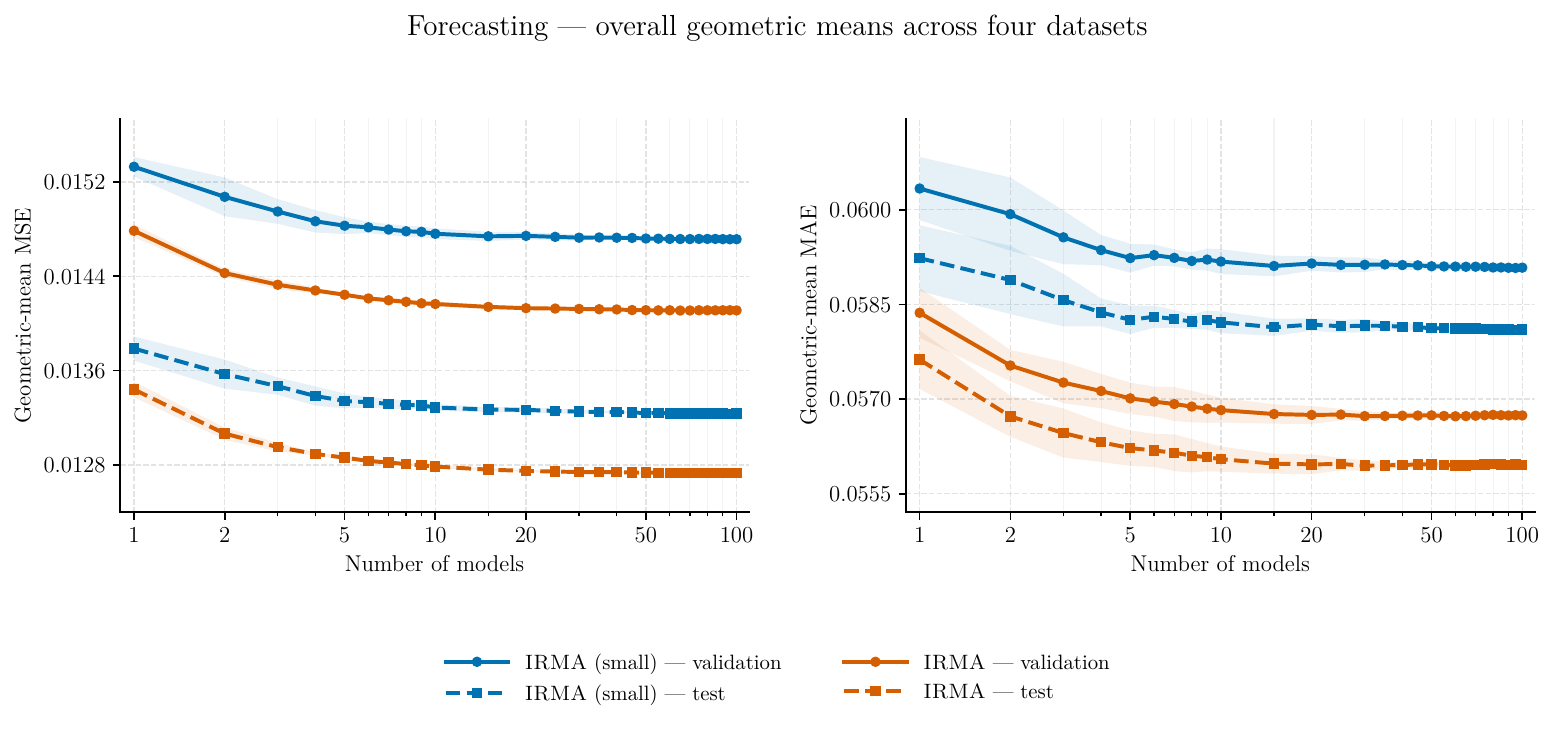}
    \caption{Overall forecasting errors against ensemble size: geometric means of MSE (left) and MAE (right) across the four datasets. Metrics are aggregated across datasets within each seed, then averaged over five independent ensemble seeds; shading shows $\pm$ one sample std. Colors and line styles follow Figure~\ref{fig:ensemble-forecasting-datasets}.}
    \label{fig:ensemble-forecasting-overall}
\end{figure}

Figures~\ref{fig:ensemble-forecasting-datasets} and~\ref{fig:ensemble-forecasting-overall} show dataset-level and overall forecasting errors. Overall curves first compute a geometric mean over datasets within each ensemble seed, then average the five resulting values. This gives one overall score per seed, allowing the plots to show the std across seeds. The percentages below follow Table~\ref{tab:forecasting-results}: average seeds within each dataset, then take the geometric mean across datasets.
The reductions in mean test errors for \model{} (small) and \model{}, respectively, are:
\begin{itemize}
    \item From 1 to 10 models, MSE decreases by 3.68\% and 4.46\%; MAE decreases by 1.58\% and 2.49\%.
    \item From 10 to 100 models, MSE decreases by 0.39\% and 0.45\%; MAE decreases by 0.19\% and 0.16\%.
    \item From 1 to 100 models, MSE decreases by 4.06\% and 4.89\%; MAE decreases by 1.77\% and 2.65\%.
\end{itemize}
Most improvement therefore occurs within the first 10 members; using ten times as many members yields only modest further gains.

\FloatBarrier

\subsection{Classification}
\begin{figure}[!htbp]
    \centering
    \includegraphics[width=\linewidth]{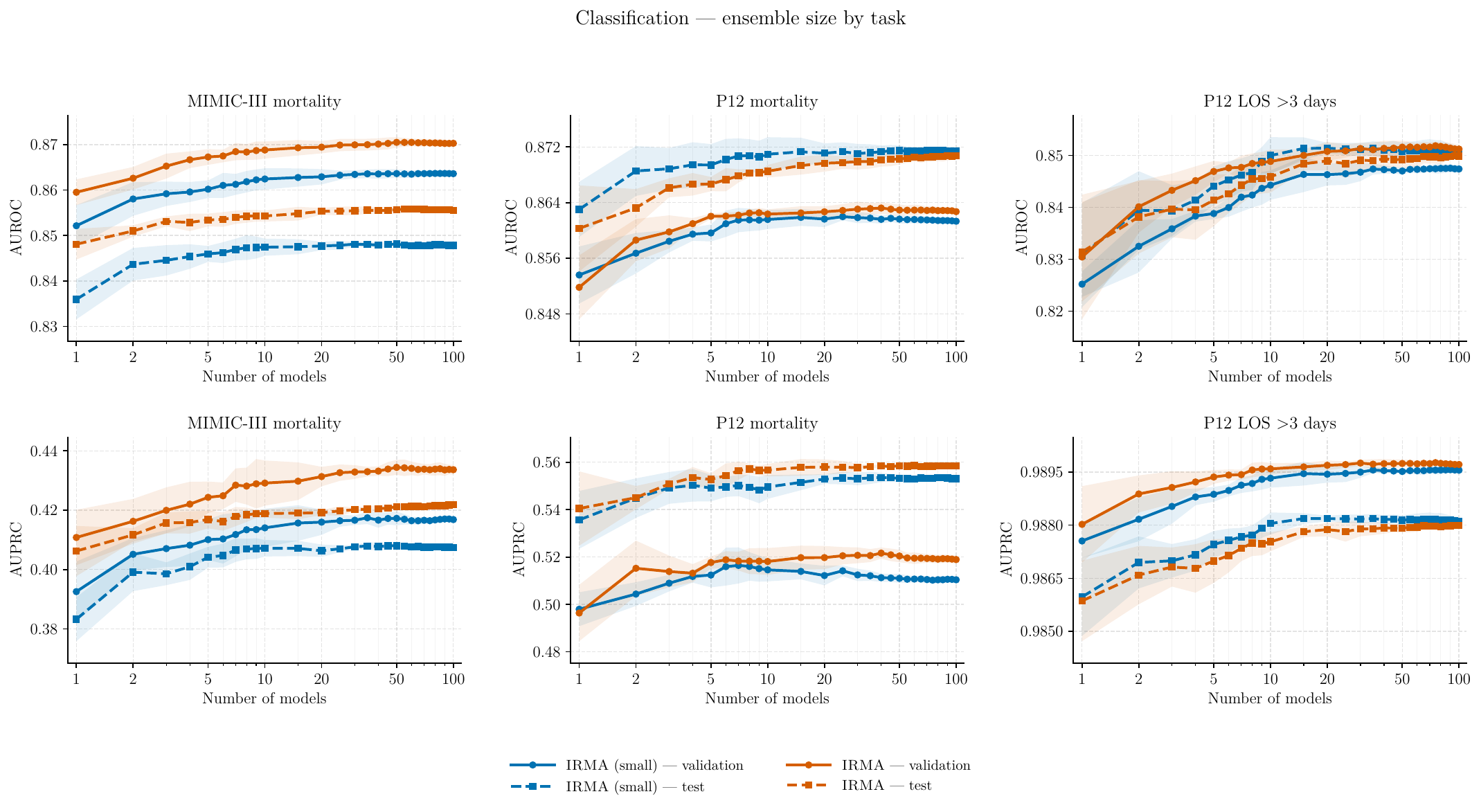}
    \caption{Classification performance against ensemble size for each task, using the selected \model{} (small) and \model{} configurations with up to 100 members. Top: AUROC; bottom: AUPRC. Blue and orange identify \model{} (small) and \model{}; solid circles and dashed squares indicate validation and test, respectively. Curves average five independent ensemble seeds; shading shows $\pm$ one sample std. Each ensemble averages its members' predicted class probabilities.}
    \label{fig:ensemble-classification-tasks}
\end{figure}

\begin{figure}[!htbp]
    \centering
    \includegraphics[width=\linewidth]{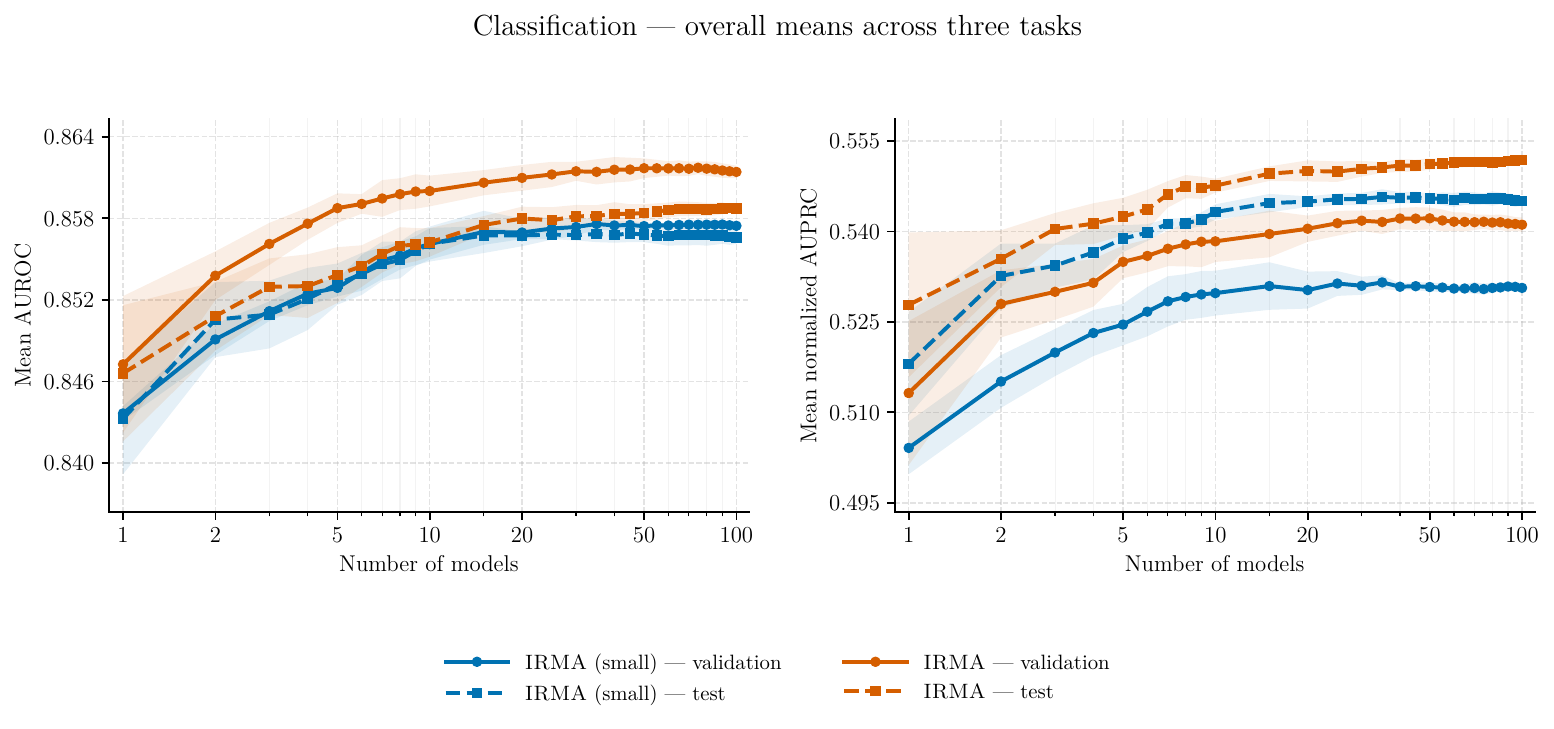}
    \caption{Overall classification performance against ensemble size: arithmetic means of AUROC (left) and normalized AUPRC (right) across the three tasks. Metrics are aggregated across tasks within each seed, then averaged over five independent ensemble seeds; shading shows $\pm$ one sample std. Colors and line styles follow Figure~\ref{fig:ensemble-classification-tasks}.}
    \label{fig:ensemble-classification-overall}
\end{figure}

Figures~\ref{fig:ensemble-classification-tasks} and~\ref{fig:ensemble-classification-overall} show task-level and overall classification performance. Overall curves average task metrics within each seed, using nAUPRC, and then average over seeds.
The gains in mean test scores for \model{} (small) and \model{}, respectively, are:
\begin{itemize}
    \item From 1 to 10 models, AUROC increases by 1.54 and 1.00~pp; nAUPRC increases by 2.85 and 2.24~pp.
    \item From 10 to 100 models, AUROC increases by 0.05 and 0.25~pp; nAUPRC increases by 0.18 and 0.42~pp.
    \item From 1 to 100 models, AUROC increases by 1.59 and 1.25~pp; nAUPRC increases by 3.03 and 2.67~pp.
\end{itemize}
Most improvement again occurs within the first 10 members. The gains are not monotonic: the small ensemble's mean test AUROC is 0.02~pp higher at 50 members than at 100. Ensemble size is not selected using these test curves.

\FloatBarrier

\end{document}